\documentclass[10pt,twocolumn,letterpaper]{article}
\usepackage[pagenumbers]{cvpr}
\usepackage{cuted} %

\usepackage{currfile} %

\usepackage{caption} %
\usepackage{xspace}
\newcommand{\method}{ARMA\xspace}
\newcommand{\mend}{Caliper\xspace}
\newcommand{\bench}{Caliper-3D Dataset\xspace}
\newcommand{\readout}{Mask Readout\xspace}  %

\usepackage{booktabs}
\usepackage{pifont}
\newcommand{\cmark}{\textcolor{green!55!black}{\ding{51}}}

\usepackage{multirow}
\usepackage{amsmath,amssymb}

\definecolor{cvprblue}{rgb}{0.21,0.49,0.74}
\usepackage[pagebackref,breaklinks,colorlinks,allcolors=cvprblue]{hyperref}
\def\confName{}
\def\confYear{}

\title{Measure, Don't Memorize:\\Scale-Equivariant Metric Grounding for 3D Large Language Models}

\author{Zimo Xu\\
The University of Tokyo\\
{\tt\small xuzimo333@g.ecc.u-tokyo.ac.jp}
\and
Xiuxi Pan\\
Yodo Labs Inc.\\
{\tt\small pan@yodolabs.jp}
}

\begin{document}
\maketitle
\begin{strip}
\centering
\raisebox{-0.5\height}{\includegraphics[width=.6\linewidth]{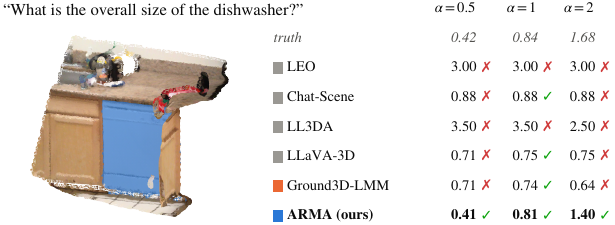}}\hfill
\raisebox{-0.5\height}{\includegraphics[width=.36\linewidth]{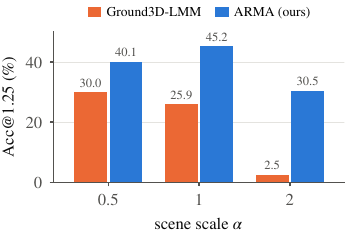}}
\captionsetup{hypcap=false}
\captionof{figure}{\textbf{3D-LLMs answer metric questions from memory.}
Uniformly rescaling a scene by $\alpha$ multiplies every correct size by $\alpha$.
Open 3D-LLMs return nearly the same answer at every scale: on $547$ ScanNet objects their mean scale slopes lie between $-0.12$ and $0.35$, where $1$ means the answer follows the scene. Ground3D-LMM, for example, has slopes of $0.02$ / $0.00$, and its accuracy falls from $25.9\%$ at $\alpha=1$ to $2.5\%$ at $\alpha=2$.
\method follows the scene (slopes $0.80$ / $0.77$) and is the most accurate model at every scale, with $30.5\%$ at $\alpha=2$ (right: Acc@1.25 on the same objects).
Left: overall size of a dishwasher (longest side, m). Ground3D-LMM, Chat-Scene, and LLaVA-3D are correct at the original scale and keep their answers when the scene is rescaled. \method stays correct at all three scales.}
\captionsetup{hypcap=true}
\label{fig:teaser}
\end{strip}

\begin{abstract}
3D large language models (3D-LLMs) answer metric questions such as ``how long is the couch?'' from point clouds.
We test whether they measure or recall: rescaling a scene by $\alpha$ multiplies every correct size by $\alpha$, yet the answers of five open 3D-LLMs barely move, with mean scale slopes between $-0.12$ and $0.35$ where a model that measures has slope $1$.
Part of the cause lies in the training data: masks lifted from 2D segmentations usually cover only part of the object (only $29\%$ of ScanNet masks are correct), so measuring the whole object is scored as an error.
We repair the masks with an LLM agent, \textbf{\mend}, which finds the right mask for $90\%$ / $91\%$ of ScanNet / ScanNet++ instances, and tighten their boundaries with SAM~2. We release the result as \textbf{\bench}.
Correct labels stop penalizing measurement, but a model measures only if it can see metric geometry and has learned it.
The \textbf{\readout} module exposes the geometry of the model's own predicted mask in a scale-equivariant form, and training on scenes rescaled together with their answers makes reading it necessary.
The resulting model, \textbf{\method}, follows the scene (slopes $0.80$ / $0.77$), is the most accurate at every scale on ScanNet, and leads Ground3D-LMM by more than \textbf{15 pp} on rescaled ScanNet++ scenes, by \textbf{5.6 pp} on the repaired ScanNet ground truth, and on the independently annotated VSI-Bench and ReVSI.
Metric answers become measurements once the labels are correct, the geometry is readable, and recall stops paying off.
\end{abstract}

\section{Introduction}
\label{sec:intro}

A question such as ``how long is the couch?'' has one correct answer, fixed by the geometry of the scene.
3D large language models (3D-LLMs) now take point clouds as input, ground the referred object, and answer such questions in meters~\cite{3dllm,ground3dlmm,leo,chatscene,ll3da,llava3d}, and spatial benchmarks score these answers directly~\cite{vsibench,revsi}.
Their accuracy, however, does not reveal how the answer was obtained: a model that has learned from text that couches are about two meters long can answer correctly without using the point cloud.
Whether 3D-LLMs measure or recall is the question we investigate in this paper.

Blind baselines and counterfactual images have shown that multimodal models rely on language priors~\cite{real3dqa,pvp,indoor2open,illposed}.
In 3D, whether a model measures can be tested directly.
Uniformly rescaling the input by $\alpha$ multiplies every correct size and distance by $\alpha$ and leaves category, layout, and appearance unchanged; a model that measures should follow the scale, and a model that recalls should not.
On $547$ uniquely identifiable objects from the ScanNet validation scenes, the answers of Ground3D-LMM~\cite{ground3dlmm}, LEO~\cite{leo}, Chat-Scene~\cite{chatscene}, LL3DA~\cite{ll3da}, and LLaVA-3D~\cite{llava3d} barely move under $\alpha\in\{0.5,2\}$: their mean scale slopes lie between $-0.12$ and $0.35$ (a model that measures has slope $1$).
Yet the mask Ground3D-LMM predicts measures each object correctly at every scale (slope $0.98$): the geometry is already in the model's output, and its answer ignores it.

Why would a model that segments the object not learn to measure it?
We examine the supervision of Ground3D-LMM, which provides point-level masks together with size and distance answers.
A random audit finds only $29\%$ of ScanNet object masks correct, and the errors point in one direction: when the masks are repaired, $2{,}175$ of $2{,}189$ repairs only add points.
Size answers computed from these masks are therefore systematically small, and a model that measured the whole object would be marked wrong.

If the supervision is one cause, correcting it should change how models are ranked and what they learn.
We build \textbf{\mend}, an LLM agent that inspects every instance from multiple viewpoints and repairs its mask with geometric tools, deciding whether to keep, repair, or void it; answers are recomputed with the benchmark's own definitions.
Human audits find the repaired masks correct for $90\%$ of ScanNet~\cite{scannet} and $91\%$ of ScanNet++~\cite{scannetpp} objects, and we repair every instance of the training and validation sets of both datasets ($91{,}786$ in total) and release the result as \textbf{\bench}.

Correct labels remove the penalty for measuring, but a model measures only if it can see metric geometry and has a reason to use it.
\textbf{\readout} supplies the first: the language model reads size and distance tokens computed from the raw points inside its own predicted mask, so the tokens scale with the scene.
\textbf{Scale-equivariant training} supplies the second: training scenes are rescaled together with the numbers in their questions and answers, so a recalled typical size is wrong at almost every scale.
We fine-tune Ground3D-LMM with both on \bench and call the resulting model \textbf{\method} (\emph{Anchor, Read, Measure, Answer}).

On the repaired ScanNet datasets, \method leads Ground3D-LMM by $5.6$ points, and on ScanNet++, the dataset Ground3D-LMM was trained on, it matches it.
Its answers follow the scene (slopes $0.80$ / $0.77$), it is the most accurate model at every scale on ScanNet, and it leads Ground3D-LMM by more than $15$ points on rescaled ScanNet++ scenes.
On VSI-Bench and ReVSI, whose boxes are annotated independently of Ground3D-LMM, it leads Ground3D-LMM by $8.1$ and $20.8$ points, and scale training, which only adds rescaled scenes, raises accuracy at the real scale of these benchmarks by $3.3$ and $5.9$ points: learning to measure helps even where nothing is rescaled.

Our contributions are threefold:
\begin{itemize}
  \item A diagnosis of metric scale in 3D-LLMs: their metric answers are recalled, not measured. Under uniform rescaling, five open 3D-LLMs keep their metric answers (mean scale slopes $-0.12$ to $0.35$, where $1$ means the answer follows the scene), although the mask Ground3D-LMM predicts measures the object correctly at every scale.
  \item An analysis showing that point-level metric supervision lifted from 2D segmentations is systematically incomplete and biases size answers downward; \textbf{\mend}, an agent-based procedure that repairs it; and \textbf{\bench}, the repaired and human-verified object- and part-level metric QA data on ScanNet and ScanNet++.
  \item \textbf{\method}, a 3D-LLM with two complementary parts: \textbf{\readout}, a module for grounding 3D-LLMs, here built on Ground3D-LMM, which reads the predicted region in a scale-equivariant form and brings metric scale into the model, and \textbf{scale-equivariant training}, which makes the model use this geometry.
\end{itemize}

\section{Related Work}
\label{sec:related}

\paragraph{3D-LLMs and metric grounding.}
3D-LLMs connect 3D input to a language model through multi-view point features~\cite{3dllm}, object tokens on external proposals~\cite{leo,chatscene,inst3dlmm}, scene or object point-cloud encoders~\cite{ll3da,pointllm}, or 3D position embeddings added to image and video features~\cite{llava3d,video3dllm,qwen3d}.
For grounding, LISA~\cite{lisa} decodes the embedding of a \texttt{<SEG>} token into a mask, and 3D variants decode point or superpoint masks~\cite{segpoint,reason3d,3dllava}.
Ground3D-LMM~\cite{ground3dlmm} combines point-level grounding with metric answers and releases the largest benchmark of object- and part-level size and distance questions on ScanNet and ScanNet++.
In 2D, metric spatial reasoning is learned from synthesized or scan-derived metric QA~\cite{spatialvlm,mmspatial}, depth input or depth encodings~\cite{spatialbot,spatialrgpt,sdvlm}, or reconstruction tokens~\cite{vlm3r}, and video models trained on spatial QA lead VSI-Bench~\cite{vsibench,spatialmllm}; in all of them the language model generates the number from features that carry metric scale to different degrees.
Models that output metric 3D boxes~\cite{cubellm,spatiallm} and tool pipelines~\cite{vadar,spatialpin,seeingnotmeasuring} instead read sizes from regions they predict themselves.
\method brings this measuring behavior into an end-to-end 3D-LLM: the answer reads the geometry of the mask the model predicts, in a form that is equivariant to scene scale, and the metric labels are repaired in 3D.

\paragraph{Probing language priors.}
Blind baselines reveal that many 3D QA items can be answered from text alone; Real-3DQA~\cite{real3dqa} filters such items, tests viewpoint consistency, and reweights training tokens by how hard they are for a text-only model.
Masking point coordinates leaves the accuracy of several 3D-LLMs nearly unchanged~\cite{scanreqa}.
In 2D, counterfactual images that conflict with world knowledge~\cite{pvp}, scenes with atypical sizes~\cite{indoor2open}, and evidence-channel ablations~\cite{illposed} show that VLMs fall back to category priors, but such counterfactuals must be generated or edited.
In 3D, uniform rescaling is exact: the counterfactual answer is known for every question, which makes the scale slope a calibrated measure of metric grounding.
We further trace the prior to the supervision and remove it at the data, training, and architecture levels.

\paragraph{Auditing and repairing benchmarks.}
Label errors in test sets change model rankings~\cite{northcutt2021pervasive}, and re-annotating the ImageNet validation set shrinks reported gains~\cite{beyer2020imagenet}.
COCO-ReM~\cite{cocorem} refines COCO masks and finds that models predicting sharper masks were penalized by the original annotations.
For spatial benchmarks, ReVSI~\cite{revsi} re-annotates 3D boxes because reconstruction artifacts corrupt size answers, and ReSTI~\cite{resti} audits STI-Bench~\cite{stibench} against its source annotations.
Agents that operate annotation tools have been trained to imitate human annotators in 2D interactive segmentation, including mask refinement and annotation filtering~\cite{segagent}.
\mend uses a general-purpose LLM agent, edits point-level instance masks with geometric tools, repairs the full benchmark, and verifies them against human judgments.

\paragraph{Equivariance in 3D networks.}
Equivariant networks build scale~\cite{scaleequiv3d} or similarity symmetry~\cite{equibot} into the architecture, and EquiLLM~\cite{equillm} keeps E(3) equivariance in an LLM-based model by letting the language model process invariant features while an equivariant adapter carries directions.
\method applies this division to scale for metric question answering: scale is removed from the segmentation pathway and re-enters only through geometry tokens computed from metric points.

\section{Do 3D-LLMs Read Metric Scale?}
\label{sec:diagnosis}

\paragraph{A counterfactual with a known answer.}
Let $P=\{(p_i,c_i)\}_{i=1}^{N}$ be a colored point cloud with position $p_i\in\mathbb R^3$ and RGB color $c_i$ of point $i$, $q$ a metric question about it, and $y(P,q)>0$ the correct answer, a size or a distance in meters.
A model returns the prediction $\hat y(P,q)$.
For $\alpha>0$, the intervention $T_\alpha(P)=\{(\alpha p_i,c_i)\}$ rescales the geometry only, and since sizes and distances are homogeneous of degree one in the coordinates,
\begin{equation}
  y\big(T_\alpha(P),q\big)=\alpha\,y(P,q).
  \label{eq:homog}
\end{equation}
The intervention therefore isolates the one factor that a measuring model must use and a recalling model can ignore.
We define the \emph{scale slope} of a model on $(P,q)$ as
\begin{equation}
  s_\alpha(P,q) = \frac{\log \hat y\big(T_\alpha(P),q\big) - \log \hat y(P,q)}{\log \alpha},
  \label{eq:slope}
\end{equation}
which equals $1$ for a model that satisfies \cref{eq:homog} and $0$ for a model whose answer does not depend on scale.
For answers with several numbers, $\hat y$ is the largest. Over a question set $\mathcal Q$ we report the mean slope $\bar s_\alpha=\frac{1}{|\mathcal Q|}\sum_{(P,q)\in\mathcal Q} s_\alpha(P,q)$ and the unchanged fraction $u_\alpha=\frac{1}{|\mathcal Q|}\sum_{(P,q)}\mathbf 1\big[\hat y(T_\alpha(P),q)=\hat y(P,q)\big]$.

\paragraph{Objects.}
Existing 3D-LLMs take different inputs: single RGB-D frames, scene point clouds, object proposals, or posed images.
To compare them on the same objects, we use the $80$ ScanNet validation scenes of Ground3D-LMM and keep objects whose category is unique in the scene, so that the category name identifies the target for every model.
Each object receives two questions in the Ground3D-LMM templates, overall size and length, and frame-based models see the released frame in which most of the object is visible.
This gives $547$ objects ($1{,}094$ questions) at $\alpha\in\{0.5,1,2\}$.

\paragraph{Observations.}
None of the five models follows the scale (\cref{tab:probe}): their mean slopes lie between $-0.12$ and $0.35$, and for four of them the majority of answers are identical across scales, although metric information reaches the models in different ways, from none in Chat-Scene, whose object features come from unit-normalized points, to metric box sizes in LEO, point heights and fixed-radius point grouping in meters in LL3DA, and back-projected world coordinates in LLaVA-3D.
The answers cluster on typical category sizes, often round numbers (a couch is ``3\,m long'' at every scale): metric input alone does not make a model use it (the four general 3D-LLMs receive an answer prefix, \cref{sec:supp_probe}).

\paragraph{The scale exists in the model's own output.}
Ground3D-LMM segments the object it is asked about, and measuring its predicted mask with \cref{eq:size} follows the scene (slopes $0.98$ and $0.98$) and is equally accurate at every scale ($45.5$--$47.3$), whereas its text answer reaches $25.9$ at $\alpha=1$ and $2.2$ at $\alpha=2$ (\cref{tab:selfmeasure}).
The model localizes the object, and the geometry needed for a metric answer is in its output; the language model does not read it.
\method (\cref{sec:method}) closes most of this gap: its answers follow the scene (slopes $0.79$ at both scales) and come within $1.6$ points of its own mask at $\alpha=1$ ($45.9$ vs.\ $47.5$); the remaining gap lies in the rescaled scenes ($29.9$ vs.\ $47.4$ at $\alpha=2$).

\begin{table}[t]
\centering
\footnotesize
\setlength{\tabcolsep}{4pt}
\begin{tabular}{@{}lccccc@{}}
\toprule
& & \multicolumn{2}{c}{mean slope $\bar s_\alpha\uparrow$} & \multicolumn{2}{c}{unchanged (\%)$\downarrow$} \\
\cmidrule(lr){3-4}\cmidrule(lr){5-6}
Model & numeric & $\alpha{=}0.5$ & $\alpha{=}2$ & $\alpha{=}0.5$ & $\alpha{=}2$ \\
\midrule
LEO~\cite{leo}            & 95\% & 0.17 & 0.07 & 69 & 74 \\
Chat-Scene~\cite{chatscene} & 100\% & 0.00 & 0.00 & 100 & 100 \\
LL3DA~\cite{ll3da}        & 54\% & $-$0.12 & 0.35 & 39 & 30 \\
LLaVA-3D~\cite{llava3d}   & 95\% & 0.21 & 0.29 & 65 & 66 \\
Ground3D-LMM~\cite{ground3dlmm} & 100\% & 0.02 & 0.00 & 55 & 54 \\
\method (ours)            & 100\% & \textbf{0.80} & \textbf{0.77} & \textbf{1} & \textbf{1} \\
\bottomrule
\end{tabular}
\caption{\textbf{Scale intervention} on $547$ ScanNet objects. Slope $1$: the answer follows the scene; $0$: it ignores it.}
\label{tab:probe}
\end{table}

\begin{table}[t]
\centering
\footnotesize
\setlength{\tabcolsep}{3.5pt}
\begin{tabular}{@{}llcccc@{}}
\toprule
& & mean slope & \multicolumn{3}{c}{Acc@1.25$\uparrow$} \\
\cmidrule(lr){3-3}\cmidrule(lr){4-6}
Model & read from & $\alpha{=}0.5$ / $2$ & $\alpha{=}0.5$ & $\alpha{=}1$ & $\alpha{=}2$ \\
\midrule
\multirow{2}{*}{Ground3D-LMM} & text answer & 0.03 / $-$0.02 & 29.9 & 25.9 & 2.2 \\
 & own mask & 0.98 / 0.98 & 45.5 & 47.3 & 46.3 \\
\midrule
\multirow{2}{*}{\method (ours)} & text answer & 0.79 / 0.79 & 40.0 & 45.9 & 29.9 \\
 & own mask & 1.01 / 1.00 & 47.5 & 47.5 & 47.4 \\
\bottomrule
\end{tabular}
\caption{\textbf{Text answer versus own mask} on the $547$ ScanNet objects. Own mask: size of the model's predicted mask (\cref{eq:size}). Rerun with mask export.}
\label{tab:selfmeasure}
\end{table}

\section{Where Does the Prior Come From?}
\label{sec:bench}
\begin{figure*}[t]
\centering
\includegraphics[width=\linewidth]{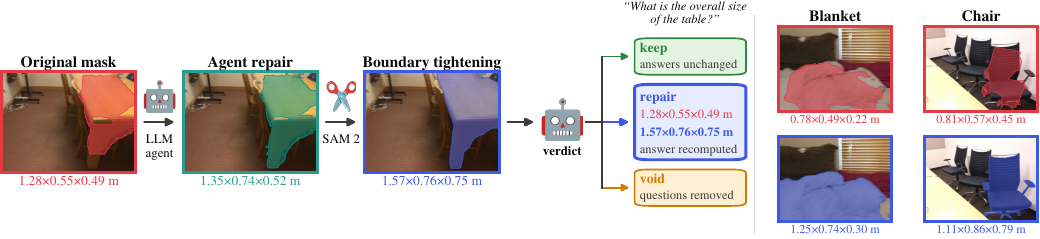}
\par\medskip
\begin{minipage}[c]{0.47\linewidth}
\centering\footnotesize\setlength{\tabcolsep}{2.5pt}
\begin{tabular}{@{}lccccc@{}}
\toprule
& instances & keep & repair & void & numeric QA \\
\midrule
ScanNet val   & 3,203 & 170 & 2,759 & 274 & 30,071 $\to$ 24,565 \\
ScanNet++ val & 1,692 & 195 & 1,295 & 202 & 15,936 $\to$ 12,381 \\
ScanNet train & 57,417 & 2,992 & 47,351 & 7,074 & 538,390 $\to$ 420,928 \\
ScanNet++ train & 29,474 & 3,316 & 21,156 & 5,002 & 277,098 $\to$ 203,223 \\
\bottomrule
\end{tabular}
\end{minipage}\hfill
\begin{minipage}[c]{0.52\linewidth}
\centering
\includegraphics[width=\linewidth]{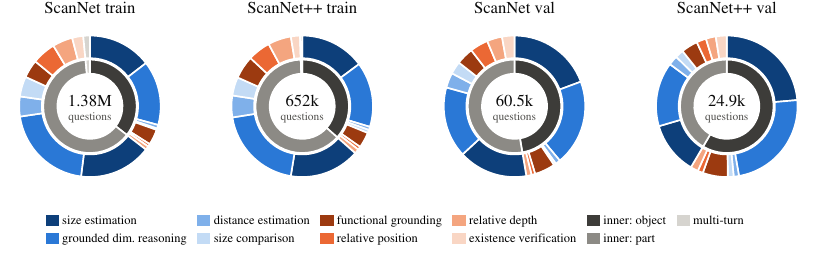}
\end{minipage}
\caption{\textbf{\mend and \bench.} Top: a ScanNet validation instance from the original mask (red) through the agent's repair (teal) and SAM~2 boundary tightening (blue) to the verdict, which keeps the answers, recomputes them, or removes the questions; right, two more instances. Masks are 3D point sets projected into the RGB frame; more in \cref{fig:supp_mend,fig:supp_mend_spp,fig:supp_parts}. Bottom: dataset statistics (object level) and question composition by split (inner ring: object-level, part-level, multi-turn; outer ring: tasks, numeric in blue).}
\label{fig:mend_examples}\label{tab:bench_stats}\label{fig:supp_bench}
\end{figure*}

\subsection{Masks are incomplete}
In Ground3D-LMM~\cite{ground3dlmm}, each frame is a back-projected depth image, and an object is annotated by a mask $M\subseteq\{1,\dots,N\}$ over its points.
Answers are functions of the masks: the size of $M$ is the vector of its extents along the principal axes of its points,
\begin{equation}
  \mathbf s(M)=\operatorname{sort}_{\downarrow}\Big(\big[\operatorname{pct}_{99}(V^\top p_i)-\operatorname{pct}_{1}(V^\top p_i)\big]_{i\in M}\Big),
  \label{eq:size}
\end{equation}
where $V$ holds the eigenvectors of the covariance of $\{p_i\}_{i\in M}$, and the distance between two masks is a percentile of their symmetric nearest-neighbor distances.
The masks are produced by prompting a VLM for 2D boxes, segmenting them with SAM~2~\cite{sam2}, and lifting the 2D masks to the frame's points with dominant-instance filtering, erosion, and $5$--$95\%$ percentile clipping.
Each of these steps can only remove points from the visible object, and when the 2D mask lands on the wrong surface, the lifted mask is a fragment of a wall or tabletop.
Lifting 2D masks is a convenient source of 3D labels and is also used to train 3D reasoning segmentation~\cite{mllmfor3d}; we examine what it implies for metric supervision.

\begin{figure}[t]
\centering
\includegraphics[width=\linewidth]{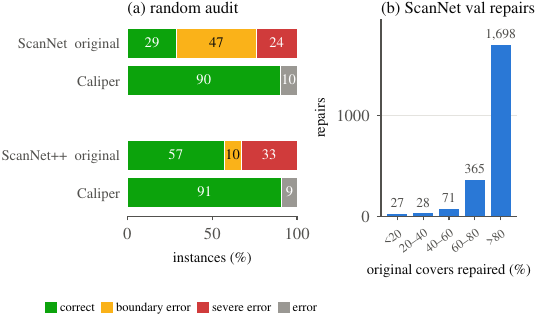}
\caption{\textbf{Original masks are incomplete; repaired masks are mostly correct.}
(a) Human audit of uniform random samples of object instances ($n{=}100$ each).
(b) Fraction of the repaired object covered by the original mask over the $2{,}189$ ScanNet validation instances repaired by Caliper.}
\label{fig:audit}
\end{figure}

A uniform random sample of object instances shows that only $29\%$ of ScanNet and $57\%$ of ScanNet++ masks are correct (\cref{fig:audit}a).
$24\%$ of ScanNet and $33\%$ of ScanNet++ masks are severely wrong (an incorrect object, a fragment, or an object not visible in the frame), and a further $47\%$ and $10\%$ have boundary-level errors.
Let $M^{o}$ be an original mask and $M^{r}$ its repair.
The errors are one-sided: among the $2{,}189$ ScanNet validation masks that the agent of \cref{sec:repair} repairs before boundary tightening, which also removes background points along the boundary, $M^{o}\subseteq M^{r}$ holds for $2{,}175$, and the coverage $\kappa=|M^{o}\cap M^{r}|/|M^{r}|$ is below $0.6$ in $126$ cases (\cref{fig:audit}b).
Since the extents in \cref{eq:size} of a point subset rarely exceed those of the full object, size answers computed from $M^{o}$ are biased small.
Under this supervision, a model that measures the object it segments is scored as wrong, while a model that outputs typical category sizes is unaffected by the mask, in evaluation and training.

\subsection{Repairing the masks}
\label{sec:repair}
Testing whether the supervision drives the behavior requires corrected masks for the whole benchmark, including the $57{,}417$ object instances of the ScanNet training set, which rules out manual re-annotation.
We repair each instance with an LLM agent \textbf{\mend} that sees the question context and multi-view renders of the frame's point cloud with the current mask highlighted, and edits the mask with geometric operations on superpoints, instances, and box regions.
For every instance the agent returns a decision $d\in\{\textsc{keep},\textsc{repair},\textsc{void}\}$ and, for \textsc{repair}, a new mask $M^{r}$; \textsc{void} means that the object cannot be identified or is not visible.
Since the edits are unions of superpoints, a boundary-tightening stage then refines each mask on the RGB frame with SAM~2~\cite{sam2}, prompted by the projection of the agent's mask and lifted back to the points.
On a uniform random sample of $100$ ScanNet validation instances, judged correct only if the object is right and the boundary is tight, the agent alone reaches $13\%$ and the agent with boundary tightening $84\%$; tightening improves $76$ instances and degrades none (\cref{fig:mend_examples}).
The agent setup, toolkit, boundary tightening, and write-back rules are detailed in \cref{sec:supp_repair}.

Answers are then recomputed from the repaired masks with the benchmark's own definitions (\cref{eq:size} and the distance) and written into the original answer templates; questions about voided instances, distances to the camera, whose pose is not part of the input, and size comparisons whose ordering flips are removed (\cref{sec:supp_writeback}).

\subsection{\bench}
\Cref{tab:bench_stats} summarizes the repaired data; \cref{sec:supp_bench} lists its tasks and question counts.
On random samples, human verification finds the right object in the repaired masks for $90\%$ of ScanNet and $91\%$ of ScanNet++ instances, compared with $29\%$ and $57\%$ of correct masks in the original annotation; with the stricter criterion of a tight boundary, ScanNet++ rises from $28\%$ to $84\%$ (\cref{sec:supp_audit}).
The released ScanNet++ answers agree with their own masks within $10\%$ for only $20\%$ of the questions, so both the original and the repaired ScanNet++ ground truth recompute every answer from the masks with \cref{eq:size} and the distance definition.

\section{Method}
\label{sec:method}

Correct masks remove the penalty for measuring, but they do not by themselves give a model a reason or a means to measure.
\Cref{sec:diagnosis} shows that metric input is ignored even when it is present, and in natural scenes a category predicts its size to within a factor of about two.
We therefore examine two further conditions: that the measurement be \emph{observable} to the language model in a form tied to the region it grounds, and that it be \emph{required}, in the sense that the category alone no longer predicts the answer.
We study them on the Ground3D-LMM architecture: a sparse 3D U-Net initialized from UniSeg3D~\cite{uniseg3d} encodes the frame's point cloud, a Qwen3-VL-4B language model~\cite{qwen3vl} receives point tokens, and following LISA~\cite{lisa}, a segmentation head decodes superpoint masks~\cite{spt} from the hidden state of a \texttt{<SEG>} token.
We refer to the resulting model as \method.

\subsection{Making the measurement observable}
\label{sec:readout}
A language model that sees point tokens has to infer a size implicitly from features that also encode appearance and category.
We instead give it the geometry of the region it has just grounded.
\method answers in two passes: the first predicts the segmentation logits $z_i$ of the referred region over the frame points $\{p_i\}$, and the second answers with geometry tokens computed from that region.
With soft-mask weights $w_i=\sigma(z_i)/\sum_j\sigma(z_j)$, we compute the region center $\mu=\sum_i w_i p_i$, the weighted covariance $\Sigma=\sum_i w_i (p_i-\mu)(p_i-\mu)^\top$, and the region radius $r=\sqrt{\operatorname{tr}\Sigma}$.
The size definitions of the benchmark are extents along principal directions, so the covariance and directional extents are the natural quantities to expose.
Each referred region contributes three groups of tokens.
\begin{itemize}
\item \textbf{Attention tokens} ($K$) summarize what the region contains. Learned queries $\mathbf q_k$ attend over point embeddings $\mathbf e_i=\phi\big(\mathbf f_i,\,(p_i-\mu)/r,\,\|p_i-\mu\|/r,\,\log h_i\big)$, where $\mathbf f_i$ is the encoder feature and $h_i$ the height above the floor, with weights
\begin{equation}
  a_{ki}=\operatorname{softmax}_i\big(\mathbf q_k^\top W_K\mathbf e_i/\sqrt{d}+\log\sigma(z_i)\big),
  \label{eq:attn}
\end{equation}
so that points outside the mask do not contribute.
\item \textbf{Covariance token} summarizes the second-order shape: the $\log$ variances and the correlations of $\Sigma$, together with the $\log$ height of $\mu$, its direction and $\log$ distance from the frame center, and the $\log$ mask mass.
\item \textbf{Extent tokens} ($K_e$) expose the quantities that \cref{eq:size} measures. For a unit direction $u$, let $x_i=u^\top(p_i-\mu)$ and $\pi_i=\gamma\,\tfrac{r}{r_0}\log\sigma(z_i)$; the soft upper and lower supports
\begin{equation}
  h^{\pm}(u)=\sum_i \operatorname{softmax}_i\!\Big(\frac{\pm x_i+\pi_i}{\tau\, r/r_0}\Big)\,x_i
  \label{eq:support}
\end{equation}
give a differentiable extent $e(u)=h^{+}(u)-h^{-}(u)$, which approaches $\max_{i\in M}x_i-\min_{i\in M}x_i$ as $\tau\to0$.
We evaluate $e(u)$ on $D$ directions spread uniformly over a hemisphere and group consecutive directions into $K_e$ tokens of $\big(\log e(u),\log h^{+}(u),\log(-h^{-}(u)),u\big)$.
\end{itemize}
The values of $K$, $K_e$, $D$, $\tau$, $\gamma$, and $r_0$ are listed in \cref{tab:supp_hparams}.
A region with negligible mask mass yields a single learned \emph{no-region} token, so that empty predictions do not produce geometry from noise.
The model is trained with $\mathcal L=\mathcal L_{\text{ans}}+\mathcal L_{\text{seg}}$, the cross-entropy of the answer tokens of the second pass and the mask losses of Ground3D-LMM.

\paragraph{Scale enters only through the readout.}
The 3D encoder normalizes its coordinate channels, so the segmentation logits are invariant to rescaling; under $T_\alpha$, every length-valued input of the geometry tokens then shifts by exactly $\log\alpha$ and every other input is unchanged.
A model that reads these tokens can therefore satisfy \cref{eq:homog}; whether it reads them rather than the category name is decided by training.

\subsection{Making the measurement required}
\label{sec:scaleaug}
To remove the category--size shortcut, each training sample $(P,q,y)$ is replaced by $\big(T_{\lambda}(P),\,q_\lambda,\,\lambda y\big)$, where $q_\lambda$ multiplies every measurement mentioned in $q$ by $\lambda$ and voxel sizes are scaled accordingly; by \cref{eq:homog}, the rescaled sample is again correct.
The factor is drawn as
\begin{equation}
  \lambda=\begin{cases}
  1 & \text{w.p. } p_0,\\
  1+(t-1)\,\rho_k & \text{w.p. } (1-p_0)/2,\\
  \big(1+(t-1)\,\rho_k\big)^{-1} & \text{w.p. } (1-p_0)/2,
  \end{cases}
  \label{eq:scaleaug}
\end{equation}
with $t\sim\mathcal N_{[1,\,t_{\max}]}(\mu_t,\sigma_t^2)$, a normal distribution truncated to $[1,t_{\max}]$, and $\rho_k=\min\big(1,\,k/(\eta I)\big)$, which opens the range linearly over the first fraction $\eta$ of the $I$ training iterations ($k$ is the current iteration).
Shrinking is limited so that no measurement in the sampled questions falls below the answer resolution.
$p_0$, $\mu_t$, $\sigma_t$, $t_{\max}$, and $\eta$ are in \cref{sec:supp_hparams}.

\section{Experiments}
\label{sec:exp}

\begin{table*}[t]
\centering
\footnotesize
\setlength{\tabcolsep}{4pt}
\begin{tabular}{@{}lcccccccc@{}}
\toprule
& \multicolumn{4}{c}{ScanNet} & \multicolumn{4}{c}{ScanNet++} \\
\cmidrule(lr){2-5}\cmidrule(lr){6-9}
& \multicolumn{2}{c}{original GT} & \multicolumn{2}{c}{repaired GT} & \multicolumn{2}{c}{original GT} & \multicolumn{2}{c}{repaired GT} \\
\cmidrule(lr){2-3}\cmidrule(lr){4-5}\cmidrule(lr){6-7}\cmidrule(lr){8-9}
Model & Acc@1.25$\uparrow$ & APE$\downarrow$ & Acc@1.25$\uparrow$ & APE$\downarrow$ & Acc@1.25$\uparrow$ & APE$\downarrow$ & Acc@1.25$\uparrow$ & APE$\downarrow$ \\
\midrule
Text only (Qwen3-VL-4B-Instruct) & 24.37 & 263.6 & 25.41 & 202.4 & 24.23 & 207.5 & 24.96 & 184.6 \\
3D-LLaVA~\cite{3dllava} & 0.96 & 203.0 & 1.04 & 230.8 & 1.91 & 258.4 & 1.92 & 232.9 \\
Ground3D-LMM~\cite{ground3dlmm} & \underline{35.54} & \textbf{84.1} & \underline{30.85} & \textbf{63.9} & \textbf{31.08} & \underline{112.7} & \textbf{31.51} & \underline{98.4} \\
\method (ours) & \textbf{35.81} & \underline{109.9} & \textbf{36.47} & \underline{74.5} & \underline{30.27} & \textbf{111.6} & \underline{31.42} & \textbf{96.6} \\
\bottomrule
\end{tabular}
\caption{\textbf{Object-level numeric QA on \bench}, scored against the original and the repaired ground truth (question counts in \cref{tab:bench_stats}; ScanNet++ original: $14{,}190$). Text only: the VLM backbone of Ground3D-LMM without feeding the point cloud.}
\label{tab:main}
\end{table*}

\begin{table}[t]
\centering
\footnotesize
\setlength{\tabcolsep}{2.5pt}
\begin{tabular}{@{}llcc@{}}
\toprule
Model & Input & VSI-Bench (211)$\uparrow$ & ReVSI (135)$\uparrow$ \\
\midrule
Ground3D-LMM~\cite{ground3dlmm} & frame & 21.3 & \underline{31.1} \\
LEO~\cite{leo} & scene & 18.0 & 9.6 \\
Chat-Scene~\cite{chatscene} & scene & 15.2 & 8.1 \\
LL3DA~\cite{ll3da} & scene & 4.7 & 2.2 \\
LLaVA-3D~\cite{llava3d} & posed RGB-D & \underline{21.8} & 29.6 \\
\method (ours) & frame & \textbf{29.4} & \textbf{51.9} \\
\bottomrule
\end{tabular}
\caption{\textbf{Size and distance questions from VSI-Bench and ReVSI} on ScanNet (Acc@1.25). All models answer the same questions with the same templates. frame: a single RGB-D frame as a point cloud; scene: the reconstructed scene.}
\label{tab:external}
\end{table}

\begin{table}[t]
\centering
\footnotesize
\setlength{\tabcolsep}{3.5pt}
\begin{tabular}{@{}lccccc@{}}
\toprule
& \multicolumn{2}{c}{Slope$\uparrow$} & \multicolumn{3}{c}{Acc@1.25$\uparrow$} \\
\cmidrule(lr){2-3}\cmidrule(lr){4-6}
Model & $\alpha{=}0.5$ & $\alpha{=}2$ & $\alpha{=}0.5$ & $\alpha{=}1$ & $\alpha{=}2$ \\
\midrule
\multicolumn{6}{@{}l}{\emph{ScanNet}} \\
Ground3D-LMM & 0.02 & 0.00 & 29.98 & 25.90 & 2.50 \\
\method (ours) & \textbf{0.80} & \textbf{0.77} & \textbf{40.13} & \textbf{45.25} & \textbf{30.47} \\
\midrule
\multicolumn{6}{@{}l}{\emph{ScanNet++}} \\
Ground3D-LMM & 0.00 & $-$0.04 & 13.00 & \textbf{31.43} & 13.64 \\
\method (ours) & \textbf{0.77} & \textbf{0.86} & \textbf{28.49} & 30.77 & \textbf{30.20} \\
\bottomrule
\end{tabular}
\caption{\textbf{Accuracy under scene rescaling}, ground truth scaled with the scene.}
\label{tab:scale}
\end{table}

\subsection{Setup}
\paragraph{Benchmarks.}
\textbf{\bench} contains the object-level numeric questions of the Ground3D-LMM validation sets (scale estimation, grounded dimension reasoning, distance estimation, size comparison) on $80$ ScanNet and $48$ ScanNet++ scenes, each with the original and the repaired ground truth.
We evaluate on the full validation sets ($1{,}190$ ScanNet and $448$ ScanNet++ frames).
\textbf{VSI-Bench}~\cite{vsibench} and \textbf{ReVSI}~\cite{revsi}: we convert object-size and distance questions to the single-frame input by selecting a released frame in which the target is visible (\cref{sec:supp_convert}).
Every model answers the same $211$ VSI-Bench and $135$ ReVSI questions on ScanNet scenes; the breakdown into our $80$ validation scenes, scenes in the Ground3D-LMM training set, and additional questions on reconstructed frames and ScanNet++ is in \cref{tab:supp_ablation}.
\textbf{Reason3D}~\cite{reason3d} ($308$ implicit queries) and \textbf{ScanRefer}~\cite{scanrefer} ($9{,}508$ referring expressions) evaluate segmentation on full ScanNet validation scenes, without fine-tuning on them.

\paragraph{Metrics.}
For numeric answers we report Acc@1.25, the percentage of predicted values within a factor of $1.25$ of the ground truth, and the mean absolute percentage error (APE); for segmentation, mIoU and the accuracy at IoU $0.5$ (Acc@0.5).
Models are compared on identical questions.

\paragraph{Training data.}
\label{sec:train_data}
\method is fine-tuned from the released Ground3D-LMM weights on the ScanNet and ScanNet++ training sets of \bench.
ScanNet object-level answers come from the repaired masks ($420{,}928$ numeric questions, \cref{tab:bench_stats}).
The first $5$ epochs use the ScanNet++ masks as released, with every object-level answer recomputed from them with the definitions of \cref{sec:bench}, as for the ScanNet++ evaluation set ($246{,}390$ numeric questions; distances to the camera and reversed comparisons are removed); a final epoch uses the full \bench training set, in which the ScanNet++ training set is repaired by \mend as well ($7{,}735$ ScanNet++ frames, $203{,}223$ numeric questions, \cref{tab:bench_stats}).
The ablations of \cref{tab:ablation} stop after the first stage.
Optimization settings, all other hyperparameters, and the compared models are described in \cref{sec:supp_hparams}.

\subsection{Results on \bench}
\label{sec:exp_main}
\label{sec:main}

If incomplete masks penalize measurement (\cref{sec:bench}), scoring the same predictions against repaired masks should favor the predictions that cover the whole object (\cref{tab:main}).
On ScanNet, \method and Ground3D-LMM are on par on the original annotation ($+0.27$), and \method leads by $5.62$ on the repaired one, where it is the most accurate model in \cref{tab:main} ($36.47$).
The reversal comes from the recomputed answers. On the $24{,}565$ questions kept in the repaired ground truth, \method leads Ground3D-LMM by $1.27$ against the original answers and by $5.62$ against the repaired ones. The change lies in the $22{,}099$ recomputed questions: there Ground3D-LMM falls from $34.8$ to $30.7$, since its answers agreed with the truncated extents, while \method rises from $36.6$ to $37.3$. The other $1.0$ point comes from the $5{,}506$ removed questions (irreparable instances, distances to the camera), on which \method is $4.2$ points weaker. ReVSI, re-annotated independently of \mend, confirms the gain ($+20.8$, \cref{sec:exp_external}).
The mean APE falls by a third for \method and by a quarter for Ground3D-LMM, which indicates that a large part of the original error came from comparing full object extents against truncated ones.
On ScanNet++, \method is on par with Ground3D-LMM ($-0.08$ on the repaired and $-0.81$ on the original ground truth) and has the lowest APE on both columns ($97$ vs.\ $98$ and $112$ vs.\ $113$).
3D-LLaVA gives a number for only $6.5\%$ of the ScanNet questions.

\subsection{Scale intervention}
\label{sec:exp_scale}

Accuracy on rescaled scenes tells whether an answer moves by the right amount: a model that recalls typical sizes is accurate only near $\alpha=1$, a model that measures at every scale (\cref{tab:scale}).
On the $547$ ScanNet objects, \method follows the scene with slopes of $0.80$ and $0.77$, keeps $1\%$ of its answers identical, against $54$--$55\%$ for Ground3D-LMM (\cref{tab:probe}), and is more accurate than Ground3D-LMM at every scale: $40.13$, $45.25$, and $30.47$ at $\alpha=0.5$, $1$, and $2$, where Ground3D-LMM reaches $29.98$, $25.90$, and $2.50$.

On ScanNet++ the intervention separates measuring from recalling most clearly. Ground3D-LMM and \method are on par at $\alpha=1$ ($31.4$ and $30.8$), but Ground3D-LMM keeps its answers fixed (slopes $0.00$ and $-0.04$) and falls to $13.0$ and $13.6$, while \method follows the scene (slopes $0.77$ and $0.86$) and keeps $28.5$ and $30.2$, a lead of $15.5$ and $16.6$ points.

\subsection{Transfer to other benchmarks}
\label{sec:exp_external}

Questions written for other benchmarks test whether the behavior depends on the Ground3D-LMM question templates and annotation pipeline.
VSI-Bench and ReVSI define sizes and distances from their own 3D boxes, and ReVSI re-annotates them manually (\cref{tab:external}).
\method is more accurate than Ground3D-LMM on both benchmarks, by $8.1$ points on VSI-Bench and $20.8$ on ReVSI, whose re-annotated boxes are independent of the Ground3D-LMM annotation pipeline (per subset: \cref{tab:supp_ablation}).
Point-cloud 3D-LLMs that answer from the full scene reach at most $18.0$, consistent with \cref{sec:diagnosis}; LLaVA-3D, whose image features carry back-projected world coordinates, reaches $21.8$ and $29.6$ and remains below \method on both.

\subsection{Segmentation}
\label{sec:exp_seg}
\label{sec:supp_seg}

\begin{table}[t]
\centering
\footnotesize
\setlength{\tabcolsep}{3.5pt}
\begin{tabular}{@{}lccccc@{}}
\toprule
& \multicolumn{2}{c}{Single-frame mIoU} & \multicolumn{2}{c}{Reason3D} & ScanRefer \\
\cmidrule(lr){2-3}\cmidrule(lr){4-5}\cmidrule(lr){6-6}
Model & original$\uparrow$ & repaired$\uparrow$ & mIoU$\uparrow$ & Acc@.5$\uparrow$ & mIoU$\uparrow$ \\
\midrule
3D-LLaVA~\cite{3dllava} & 26.73 & 31.41 & 23.70 & \textbf{23.38} & {\color{gray}46.94$^\dagger$} \\
Ground3D-LMM & \textbf{37.70} & \underline{41.63} & \textbf{25.89} & \underline{22.40} & \underline{21.11} \\
\method (ours) & \underline{35.88} & \textbf{41.93} & \underline{24.25} & 19.16 & \textbf{22.06} \\
\bottomrule
\end{tabular}
\caption{\textbf{Segmentation.} Single frame: size questions on $264$ ScanNet validation frames, scored against the original and the repaired masks. $^\dagger$Trained on ScanRefer.}
\label{tab:seg}
\end{table}

The readout leaves grounding intact (\cref{tab:seg}). On single frames, the ranking depends on the reference masks: \method is $1.8$ mIoU below Ground3D-LMM against the original masks and $0.3$ above it against the repaired ones. All models score higher against the repaired masks, 3D-LLaVA by $4.7$, Ground3D-LMM by $3.9$, and \method by $6.1$ points, so the original masks penalize predictions that cover the whole object, the same effect that \cref{tab:main} shows for the answers. On full-scene point clouds, larger than any training frame, the two models are on par: \method is $1.6$ mIoU lower on Reason3D and $0.9$ higher on ScanRefer.

\subsection{Ablation study}
\label{sec:ablation}

\begin{table}[t]
\centering
\footnotesize
\setlength{\tabcolsep}{2pt}
\begin{tabular}{@{}ccccccc@{}}
\toprule
\begin{tabular}[b]{@{}c@{}}Mask\\Readout\end{tabular} & \begin{tabular}[b]{@{}c@{}}Scale\\Training\end{tabular} & Data & ScanNet$\uparrow$ & ScanNet++$\uparrow$ & Slope$\uparrow$ & \begin{tabular}[b]{@{}c@{}}Acc$\uparrow$\\$\alpha{=}2$\end{tabular} \\
\midrule
$\times$ & $\times$ & original & 30.85 & \underline{31.51} & 0.02\,/\,0.00 & 2.50 \\
\checkmark & $\times$ & Caliper$^\dagger$ & \textbf{37.47} & \textbf{31.72} & 0.08\,/\,0.04 & 6.52 \\
$\times$ & \checkmark & Caliper$^\dagger$ & 20.29 & 19.55 & 0.24\,/\,0.42 & 6.46 \\
\checkmark & \checkmark & original & 35.32 & 26.33 & 0.68\,/\,\textbf{0.80} & 24.68 \\
\checkmark & \checkmark & Caliper$^\dagger$ & 35.22 & 29.94 & \underline{0.79}\,/\,\underline{0.79} & \underline{27.03} \\
\checkmark & \checkmark & Caliper & \underline{36.47} & 31.42 & \textbf{0.80}\,/\,0.77 & \textbf{30.47} \\
\bottomrule
\end{tabular}
\caption{\textbf{Ablations} (Acc@1.25 on the repaired validation sets; slope at $\alpha=0.5$ / $2$ and $\mathrm{Acc}_{\alpha=2}$ on the $547$ ScanNet objects of \cref{tab:probe}). Caliper: \bench; $^\dagger$with the ScanNet++ training masks as released.}
\label{tab:ablation}
\end{table}

\begin{table}[t]
\centering
\footnotesize
\setlength{\tabcolsep}{4pt}
\begin{tabular}{@{}lcccc@{}}
\toprule
Zeroed token & slope $\alpha{=}0.5$ / $2$ & $\alpha{=}0.5$ & $\alpha{=}1$ & $\alpha{=}2$ \\
\midrule
none & \textbf{0.79} / \textbf{0.79} & \textbf{40.0} & \textbf{45.9} & \textbf{29.9} \\
attention & 0.69 / 0.67 & 37.6 & 44.8 & 25.6 \\
covariance & 0.19 / 0.31 & 12.1 & 45.8 & 20.6 \\
extent & 0.54 / 0.53 & 34.9 & 41.6 & 18.9 \\
\bottomrule
\end{tabular}
\caption{\textbf{Zeroing one readout token at inference} (Acc@1.25; same run as \cref{tab:selfmeasure}).}
\label{tab:tokzero}
\end{table}

\Cref{tab:ablation} varies the three conditions of \cref{sec:method} independently.
\readout without scale training leaves the answers nearly fixed: they barely move with the scene (slopes $0.08$ / $0.04$, $\mathrm{Acc}_{\alpha=2}=6.52$), while at $\alpha=1$ it is the most accurate model on both validation sets. A readout that exposes metric geometry is therefore not used unless the training signal requires it. Adding scale training on the same data makes the answers follow the scene (slopes $0.79$ / $0.79$) and raises $\mathrm{Acc}_{\alpha=2}$ to $27.03$, at a cost of $2.2$ points on ScanNet and $1.8$ on ScanNet++ at $\alpha=1$. Scale training without the readout fails in the other direction. Its encoder sees the rescaled voxel grid, so the answers move partly with the scene (slopes $0.24$ / $0.42$), but accuracy drops at the original scale ($20.29$ on repaired ScanNet, $10.56$ below Ground3D-LMM) and stays low at $\alpha=2$ ($6.46$): a scale signal that is not tied to the grounded region cannot satisfy rescaled labels. (All scales, benchmarks, and non-uniform scaling: \cref{tab:supp_ablation}.) The last three rows vary the data with the model fixed. Repairing the ScanNet masks and adding the ScanNet++ training set with its released masks keeps accuracy on repaired ScanNet ($35.22$ vs.\ $35.32$), raises it on ScanNet++ from $26.33$ to $29.94$, and raises the slope at $\alpha=0.5$ from $0.68$ to $0.79$ and $\mathrm{Acc}_{\alpha=2}$ from $24.68$ to $27.03$. Repairing the ScanNet++ masks as well gives \method: $+1.25$ on repaired ScanNet, whose training data are unchanged, $+1.48$ on ScanNet++, and $30.47$ at $\alpha=2$, the highest in \cref{tab:ablation}. 

Zeroing one readout token at inference shows where the scale enters (\cref{tab:tokzero}): without the covariance token the slopes fall to $0.19$ / $0.31$ while accuracy at $\alpha=1$ is unchanged, since the category still predicts the size at the training scale; the extent tokens carry most of the rest.

\subsection{Limitations}
\label{sec:limitations}
\method is trained and evaluated on single RGB-D frames, so questions whose objects do not fit in one frame are outside its input. Distance questions, $3\%$ of the data, are the one task on which \method trails Ground3D-LMM (\cref{tab:supp_pertask}); the readout encodes each referred region separately and has no token for the distance between two regions.
Part-level masks are less accurate than object-level ones, and \method is not trained on part-level numeric questions.

\section{Conclusion}
\label{sec:conclusion}

We tested whether 3D-LLMs measure the sizes and distances, using uniform rescaling, an intervention whose correct outcome is known exactly.
Five open models keep their answers when the scene changes size, although the mask Ground3D-LMM predicts measures the object correctly at every scale: the geometry reaches the model but does not determine the answer.
Part of the reason lies in the training data. Masks lifted from 2D segmentations mostly omit parts of the object, so measuring the whole object was scored as an error.
With masks repaired by \mend, a readout of the grounded region, and training on rescaled scenes, \method answers in proportion to the scene and, more importantly, takes this scale from the point cloud itself.

These results carry beyond 3D question answering.
Accuracy at the original scale does not separate measuring from recalling: Ground3D-LMM and \method are on par on ScanNet++ and differ by more than $15$ points once the scene is rescaled.
The recipe that closes the gap is small and independent of the backbone: the readout adds $33$ tokens per region computed from the points the model grounds, and scale training only rescales 3D data a model already trains on, with its answers.
For open and closed models alike, this suggests that a model measures only when the geometry is readable and training makes recalled sizes wrong, and that rescaling reveals whether a model measures or recalls.
Any model that grounds regions in metric 3D input, including models trained on robot or scanned-scene data, can adopt the readout and scale training.

We will release \mend, \bench, and the \method checkpoints.

\section*{LLM Usage Statement}
The authors take full responsibility for all content of this paper, regardless of the use of LLMs or AI tools. The tools were used as follows.

\emph{Data: repair and annotation (agent).} \mend is an LLM agent built on Claude Sonnet 5.5. For every object instance of the Ground3D-LMM ScanNet and ScanNet++ training and validation sets, it inspects the frame from several viewpoints, edits the mask with the geometric tools of \cref{sec:supp_repair}, and decides to keep, repair, or void it without per-instance human direction. The authors designed the repair protocol and the toolkit and audited random samples of the result by hand (\cref{sec:supp_audit}).

\emph{Code and implementation (assist).} An LLM agent debugged the training, evaluation, data-conversion, and analysis code, following specifications from the authors, who implemented and reviewed the code.

\emph{Experiments: execution and analysis (assist).} The authors decided which experiments to run. An LLM agent launched and monitored the training and evaluation runs, computed the reported statistics from the result files, and checked the numbers in the text against them. Every reported number comes from executing the code above.

\emph{Figures (agent).} Plots and diagrams were produced by plotting scripts that an LLM wrote and ran on the result files; the authors chose the content and reviewed every figure.

\emph{Writing (assist).} The introduction, experiments, and conclusion were written by the authors. An LLM drafted the supplementary material from the results following the authors' instructions, and condensed the related work; the authors revised and approved all text.

\emph{Related work and citations (generate).} An LLM searched for related papers and benchmarks and verified bibliographic entries against the original papers; the authors selected the works to cite.

\emph{Research ideas (assist).} The research question, hypotheses, and method were conceived by the authors; an LLM suggested refinements, such as names and additional analyses, which the authors accepted or rejected.
{
    \small
    \bibliographystyle{ieeenat_fullname}
    \bibliography{main}
}
\clearpage

\twocolumn[\centering\Large\textbf{Appendix}\vspace{1.0em}]
\setcounter{section}{0}\setcounter{table}{0}\setcounter{figure}{0}
\renewcommand{\thesection}{\Alph{section}}
\renewcommand{\thetable}{S\arabic{table}}
\renewcommand{\thefigure}{S\arabic{figure}}
\renewcommand{\theHsection}{S\Alph{section}}\renewcommand{\theHtable}{S\arabic{table}}\renewcommand{\theHfigure}{S\arabic{figure}}  %

\renewcommand{\dbltopfraction}{0.95}\renewcommand{\topfraction}{0.95}\renewcommand{\textfraction}{0.05}
\renewcommand{\dblfloatpagefraction}{0.85}\renewcommand{\floatpagefraction}{0.85}\setcounter{dbltopnumber}{3}\setcounter{topnumber}{3}

\section{\mend and \bench}
\label{sec:supp_data}
This section complements \cref{sec:bench}. It shows the errors of the original annotation (\cref{sec:supp_errors}), describes the three steps of \mend in the order of \cref{fig:mend_examples}, agent repair, boundary tightening, and verdict with write-back (\cref{sec:supp_repair}), reports the human verification of the result (\cref{sec:supp_audit}), and lists the composition of the repaired dataset (\cref{sec:supp_bench}).

\subsection{Errors in the original annotation}
\label{sec:supp_errors}
\begin{figure*}[tp]
\centering
\includegraphics[width=\linewidth]{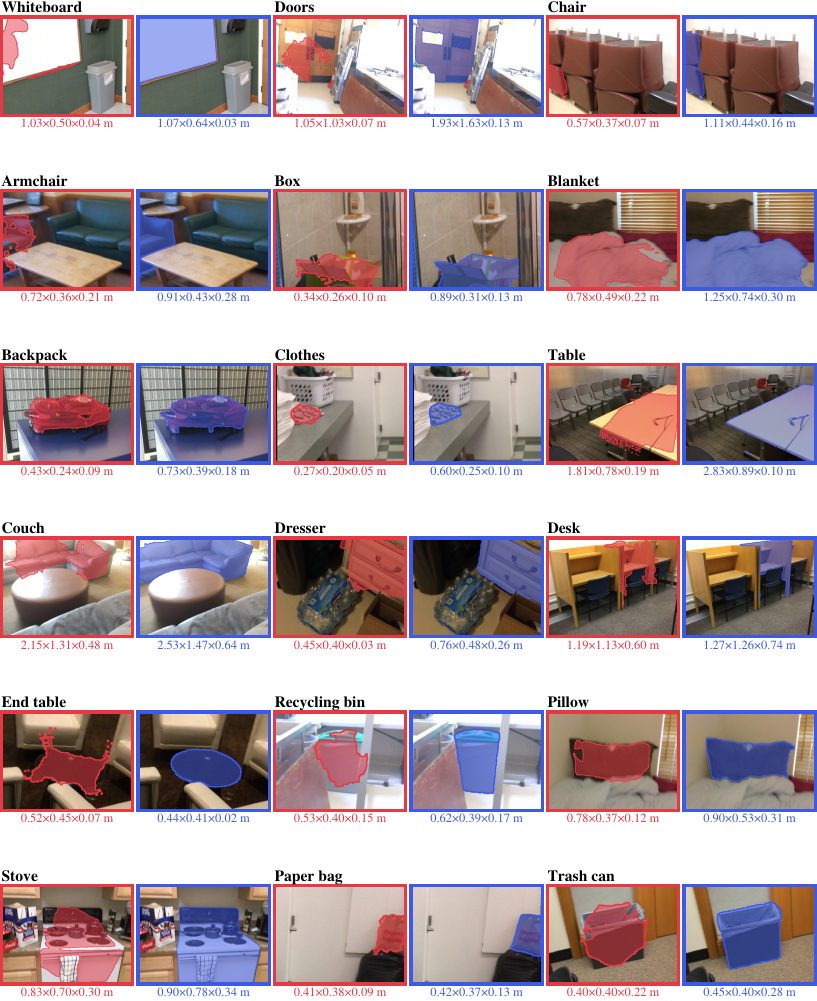}
\caption{\textbf{Original masks (red) and \mend{} masks (blue)} on ScanNet, rendered by projecting the 3D point sets into the RGB frame.}
\label{fig:supp_mend}
\end{figure*}

Of the $2{,}189$ ScanNet validation masks repaired by the agent before boundary tightening, $14$ remove any original point and none removes half of it.
The coverage $\kappa=|M^{o}\cap M^{r}|/|M^{r}|$ is below $0.2$, in $[0.2,0.4)$, $[0.4,0.6)$, $[0.6,0.8)$, and at least $0.8$ for $27$, $28$, $71$, $365$, and $1{,}698$ instances.
In the random ScanNet sample of the human verification (\cref{sec:supp_audit}), the $24$ severe errors consist of $15$ masks whose IoU with the repaired mask is below $0.8$, $5$ objects that are not visible or not identifiable in the frame, and $4$ masks that neither candidate fixes.
\Cref{fig:supp_mend} shows $18$ further instances from the random sample, one per category.
The original masks cover a fragment of the object (doors, box, clothes), miss whole parts (chair, couch, blanket, dresser), or lie on a different surface (whiteboard); boundary tightening also removes background points that the agent's superpoint edits include (end table).

\begin{figure*}[tp]
\centering
\includegraphics[width=\linewidth]{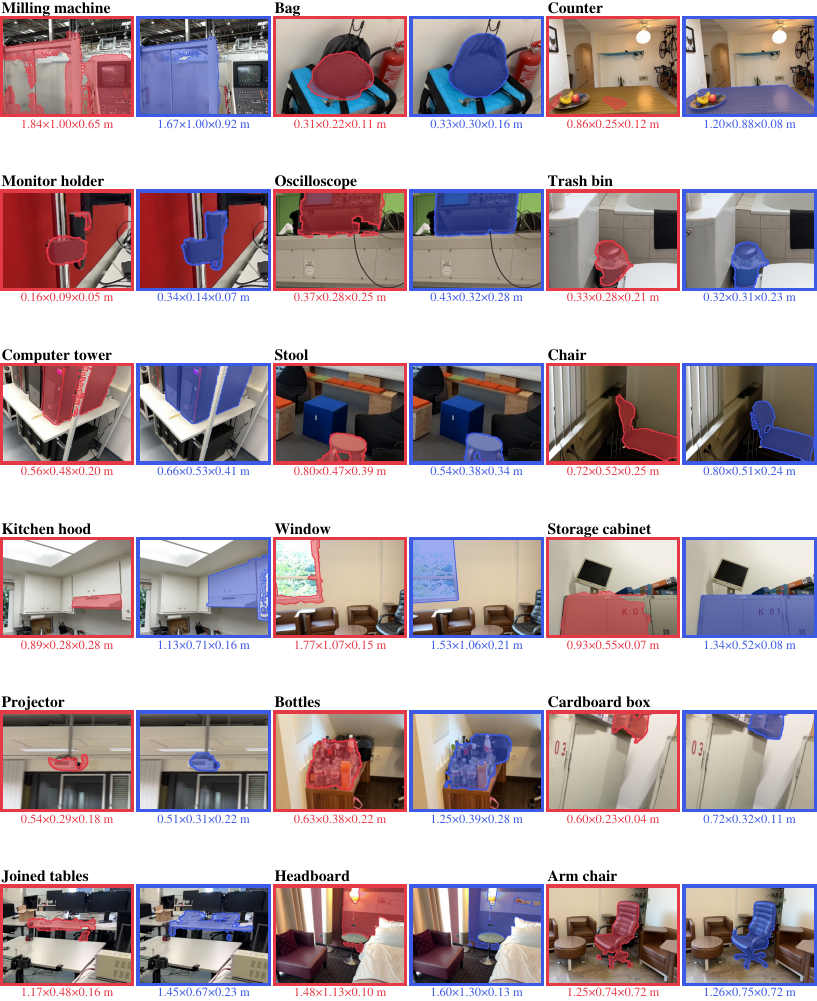}
\caption{\textbf{Original masks (red) and \mend{} masks (blue) on ScanNet++}, projected into the iPhone frame of each benchmark frame.}
\label{fig:supp_mend_spp}
\end{figure*}

\begin{figure*}[tp]
\centering
\includegraphics[width=\linewidth]{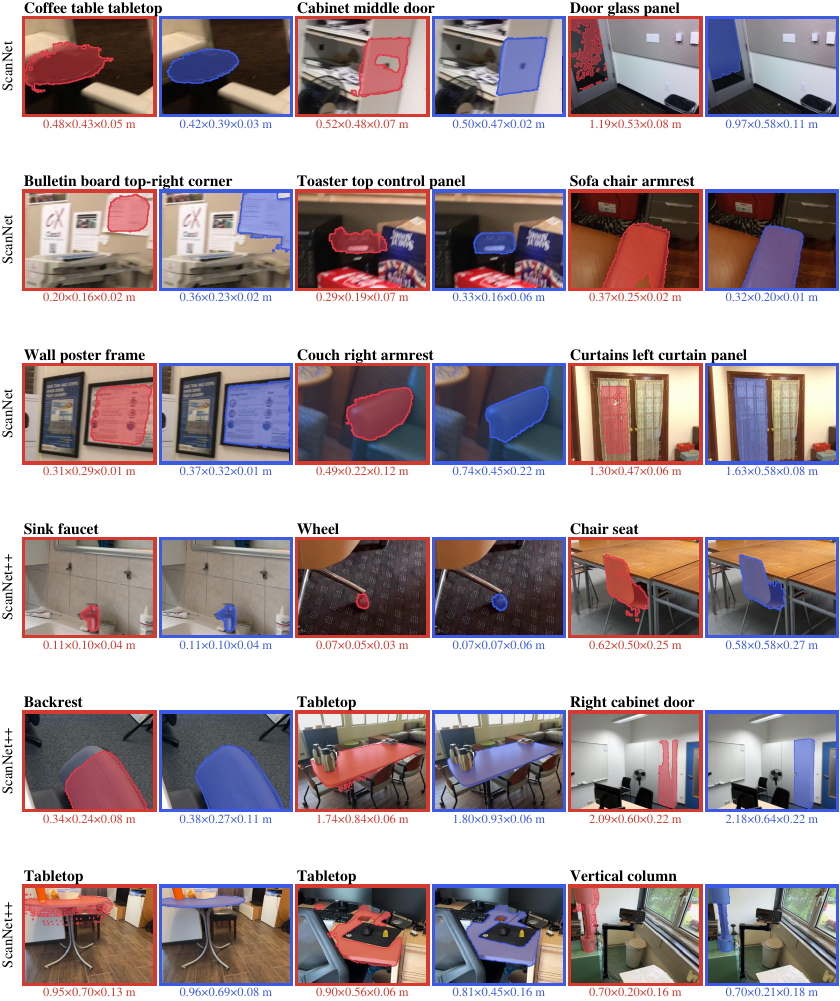}
\caption{\textbf{Original part masks (red) and \mend part masks (blue)} on part-level validation instances (top three rows: ScanNet; bottom three rows: ScanNet++), with the extents of each mask.}
\label{fig:supp_parts}
\end{figure*}

\Cref{fig:supp_mend_spp} shows the same comparison on ScanNet++, where tightening uses the iPhone frames and camera poses of the original scans and only points visible in the image are drawn. Part masks are repaired with the same procedure; \cref{fig:supp_parts} shows part-level validation instances of both datasets.

\subsection{Repair procedure}
\label{sec:supp_repair}
\mend processes every instance in three steps: an LLM agent edits the mask on the point cloud, SAM~2 tightens its boundary on the RGB frame, and the agent's verdict decides how the questions of the instance are written back.

\subsubsection{Agent repair}
\paragraph{Setup.} Each instance is repaired in an independent session of Claude Code running \texttt{claude-sonnet-5-5} with reasoning effort \emph{medium}.
The session receives only a short prompt that loads the repair protocol for a session directory. The original answers are withheld: they are a function of the original mask, which the agent does see, so they add no information about the object and would only anchor the repair to the original values. \Cref{fig:supp_prompt} reproduces the protocol.
\begin{figure*}[tp]
\centering
\fbox{\begin{minipage}{0.97\linewidth}\footnotesize\raggedright
\par\textbf{Repair one 3D ground-truth mask}\par
\par\smallskip
\par Session: \texttt{\$ARGUMENTS}
\par\smallskip
\par The annotation is a point mask for one labeled object or object part in ONE single-view RGB-D scan.
\par \textbf{Correct mask = ALL points of that thing visible in this scan, nothing else} (never-scanned parts do not count).
\par Question answers will be recomputed from your final mask. The original answers were computed from the current mask, so they always agree with it; they are hidden and are no evidence.
\par\smallskip
\par Your only tools: the shell command \texttt{mend \textless{}command\textgreater{}} (one command per call, nothing else - no \texttt{cd}, no \texttt{\&\&}, no pipes; \texttt{mend} already knows the session) and Read for images.
\par\smallskip
\par\textbf{Steps}\par
\par\smallskip
\par 1. \textbf{Identity first.} In ONE turn, run \texttt{mend brief} AND Read \texttt{\$ARGUMENTS/views/look.jpg} (it already exists).
\par\hspace*{1em}From the label, the question wording and the plain image only, decide where the thing is: position, rough size, orientation
\par\hspace*{1em}(a table top is horizontal, a door is a tall vertical panel), or that it is not visible. Write this down in one or two lines.
\par\hspace*{1em}If needed, zoom: \texttt{mend render --plain --at x,y,z} (shows superpoint ids), then Read the printed path.
\par 2. \textbf{Then the annotation.} In ONE turn, run \texttt{mend annot} AND Read \texttt{\$ARGUMENTS/views/annot.jpg}
\par\hspace*{1em}(red = original mask; blue = superpoints that may be missing, listed in the text). Compare with step 1:
\par\hspace*{1em}- same thing, complete and clean $\rightarrow$ \texttt{nochange};
\par\hspace*{1em}- same thing but missing pieces or extra points $\rightarrow$ fix the extent (step 3);
\par\hspace*{1em}- red is on something else and the real thing is visible $\rightarrow$ move it: \texttt{mend set inst:ID} / \texttt{obj:ID}, or build it from superpoints \texttt{mend set sp:...};
\par\hspace*{1em}- the thing is not visible in this scan (red marks something unrelated, or a glass/mirror surface returned no points) $\rightarrow$ \texttt{unrepairable}.
\par\hspace*{1em}Do not accept the annotation just because it exists: it is often on the wrong thing.
\par\hspace*{1em}- Only part of the thing visible (cut off by the scan edge, seen from one side) is normal: the mask is that visible part, not \texttt{unrepairable}.
\par\hspace*{1em}- Very few red points but on the right thing $\rightarrow$ complete it from the surrounding superpoints (\texttt{repaired}).
\par\hspace*{1em}- Another annotated instance with the same label (listed by \texttt{brief}) is a DIFFERENT object in the dataset: never move or merge the mask into it.
\par 3. \textbf{Edit.} \texttt{mend add|remove|set TARGET...}, \texttt{mend grow}, \texttt{mend clean}, \texttt{mend undo}. Every edit prints a diff image path
\par\hspace*{1em}(green = added, orange = removed, blue = may still be missing, numbers = superpoint ids): Read it before the next edit.
\par\hspace*{1em}TARGET = \texttt{sp:ID,ID} | \texttt{inst:ID} (same level) | \texttt{obj:ID} (object level) | \texttt{box:x0,y0,z0,x1,y1,z1} (meters).
\par\hspace*{1em}A part must lie inside its parent object. Each edit prints the new PCA size: it must be plausible for the label.
\par 4. \textbf{Check before submitting.} In the latest image: is any blue (or other unmarked) piece part of the thing - edges, rims, legs, the far side, pieces split by occlusion? Add it. Anything included that is not the thing? Remove it.
\par 5. \textbf{Submit exactly once:} \texttt{mend submit --status repaired|nochange|unrepairable --reason "\textless{}one sentence\textgreater{}"}
\par\hspace*{1em}- repaired: you changed the mask and it is now correct
\par\hspace*{1em}- nochange: the original was already correct
\par\hspace*{1em}- unrepairable: the thing is not visible / not identifiable, or several candidates are equally plausible (never guess; dropping the question is a correct outcome)
\par\smallskip
\par Other commands: \texttt{mend sp} (superpoints near the mask), \texttt{mend inst [--level object|part]}, \texttt{mend show TARGET} (preview in blue, no change),
\par \texttt{mend render [--labels]} (current mask), \texttt{mend measure}, \texttt{mend reset}. Keep text between tool calls short. Use at most 20 tool calls. After \texttt{submit}, stop: no summary.
\end{minipage}}
\par\medskip
\fbox{\begin{minipage}{0.97\linewidth}\footnotesize\raggedright
\textbf{Re-check of voided instances.} The re-check uses the same skill with this paragraph inserted before the definition of a correct mask:\par\smallskip
\textbf{This is a second check.} A previous, independent check of this annotation concluded \texttt{unrepairable} (the labeled thing is not visible or cannot be identified in this scan). That conclusion is often wrong: the red annotation may already lie on the labeled thing, or the thing may be visible but small or only partly scanned. Verify it yourself with the steps below. If the red annotation is on the labeled thing (even partly visible, even with few points), the answer is \texttt{nochange} or \texttt{repaired}. Keep \texttt{unrepairable} only if, after searching the whole scan (\texttt{mend render --plain}, \texttt{mend render --plain --at x,y,z}), you are sure the thing is not visible or cannot be identified.
\end{minipage}}
\caption{\textbf{The repair protocol given to the \mend agent} (\texttt{\$ARGUMENTS} is the session directory). Each session runs \texttt{claude -p} with this protocol as the only prompt, the shell restricted to \texttt{mend} commands and the file reader. The agent first locates the target from its label and questions in a render without any mask (step 1), then compares the original annotation with that judgment to decide whether to keep it, correct its extent, replace it with the right object, or void it (step 2). It edits a copy of the annotation with the \texttt{mend} tools, checking a difference render and the PCA extents after every edit (steps 3--4), and submits once (step 5); answers are then recomputed from the submitted mask. Bottom box: the only addition in the re-check of voided instances.}
\label{fig:supp_prompt}
\end{figure*}

\begin{figure}[h]
\centering
\includegraphics[width=\linewidth]{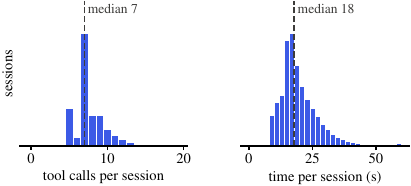}
\caption{\textbf{Tool calls and time per \mend session} for the first repair of all $91{,}786$ object instances of the four sets (dashed: median).}
\label{fig:supp_session_hist}
\end{figure}

The agent can call two tools: the \texttt{mend} command-line program, restricted to one command per call, and an image reader for the renders it produces.
All other tools, user settings, and external connectors are disabled, and any call outside this allowlist is rejected.
The protocol asks for at most $20$ tool calls; the harness enforces $40$ turns and a $1{,}200$\,s time limit per session.
Sessions run in parallel and independently, so the decision for one instance never depends on another.
\Cref{fig:supp_session_hist} shows the number of tool calls and the time of the sessions.

\paragraph{Session inputs.} A session directory contains the frame's points with colors, normals, superpoints, and instance masks at the object and part level, the target instance identifier, its label, and the questions that refer to it (without answers).
Two renders are prepared in advance.
\texttt{look} shows the frame from four directions without any mask, so that the agent first decides from the label and the question wording where the object is.
\texttt{annot} shows the original mask in red, from the whole frame and three close-up directions, with the identifiers of nearby superpoints; superpoints that may be missing from the mask are drawn in blue (\cref{sec:supp_suggest}).
Below, the \emph{annotation} is the original mask; the agent edits a copy of it, the current mask, which becomes the result when it is submitted.

\paragraph{Repair rules.} The protocol defines the target as all points of the labeled object or part that are visible in this frame and nothing else; parts that were never scanned do not count.
The agent first states where the object is from the label, the questions, and the unmarked render, and only then inspects the annotation.
It then applies the following rules:
\begin{itemize}
  \item the annotation is on the right object and complete $\Rightarrow$ \textsc{keep};
  \item the annotation is on the right object but misses pieces or includes extra points $\Rightarrow$ edit the extent;
  \item the annotation lies on something else and the object is visible $\Rightarrow$ replace the mask with the object's instance or superpoints;
  \item the object is not visible, cannot be identified, or several candidates are equally plausible $\Rightarrow$ \textsc{void}.
\end{itemize}
A partially visible object (cut by the frame boundary or seen from one side) is repaired to its visible part rather than voided.
A mask with few points on the right object is completed rather than voided.
Another annotated instance with the same label is a different object and may not be merged into the target; a part must lie inside its parent object.
Before submitting, the agent checks the last difference render for missing pieces (edges, rims, legs, regions split by occlusion) and for points that do not belong to the object.
Every submission includes a one-sentence reason.

\paragraph{Toolkit.}
\label{sec:supp_suggest}
\Cref{tab:supp_tools} lists the commands.
Edit targets are superpoints (\texttt{sp:}), instances at the same level (\texttt{inst:}), object instances (\texttt{obj:}), or axis-aligned boxes in meters (\texttt{box:}).
Every edit writes a difference render (added points green, removed points orange, suggested superpoints blue) and prints the new PCA extents of the mask, which the agent checks for plausibility against the label.
Suggested superpoints are adjacent to the mask, differ from their neighbor inside the mask by at most $0.10$ in mean RGB (on $[0,1]$) and by at most $20^\circ$ in normal direction, lie within half the mask diagonal plus $0.15$\,m of the mask center, and do not belong to another annotated instance; at most $40$ are shown, largest first.

\begin{table}[h]
\centering
\footnotesize
\setlength{\tabcolsep}{3pt}
\begin{tabular}{@{}p{0.25\linewidth}p{0.70\linewidth}@{}}
\toprule
Command & Function \\
\midrule
\texttt{brief} & label, questions, and other annotated instances with the same label \\
\texttt{annot} & original mask with nearby superpoint identifiers and suggestions \\
\texttt{render} & current mask; with options, the unmarked frame or a labeled close-up around a point \\
\texttt{sp}, \texttt{inst} & superpoints within $0.3$\,m of the mask; instances by level \\
\texttt{add}, \texttt{remove}, \texttt{set} & edit the mask with targets \texttt{sp:}, \texttt{inst:}, \texttt{obj:}, \texttt{box:} \\
\texttt{grow} & region growing over adjacent superpoints (RGB difference $\le0.12$, normal angle $\le25^\circ$, within $1.5$\,m of the mask center, at most $200$ superpoints, not into other instances) \\
\texttt{clean} & remove disconnected components smaller than $10\%$ of the mask \\
\texttt{show}, \texttt{measure} & preview a target; print PCA extents \\
\texttt{undo}, \texttt{reset} & revert the last edit or all edits \\
\texttt{submit} & decision (\textsc{repair} / \textsc{keep} / \textsc{void}) and reason \\
\bottomrule
\end{tabular}
\caption{Commands of the \mend toolkit.}
\label{tab:supp_tools}
\end{table}

\begin{figure*}[tp]
\centering
\includegraphics[width=\linewidth,height=0.92\textheight,keepaspectratio]{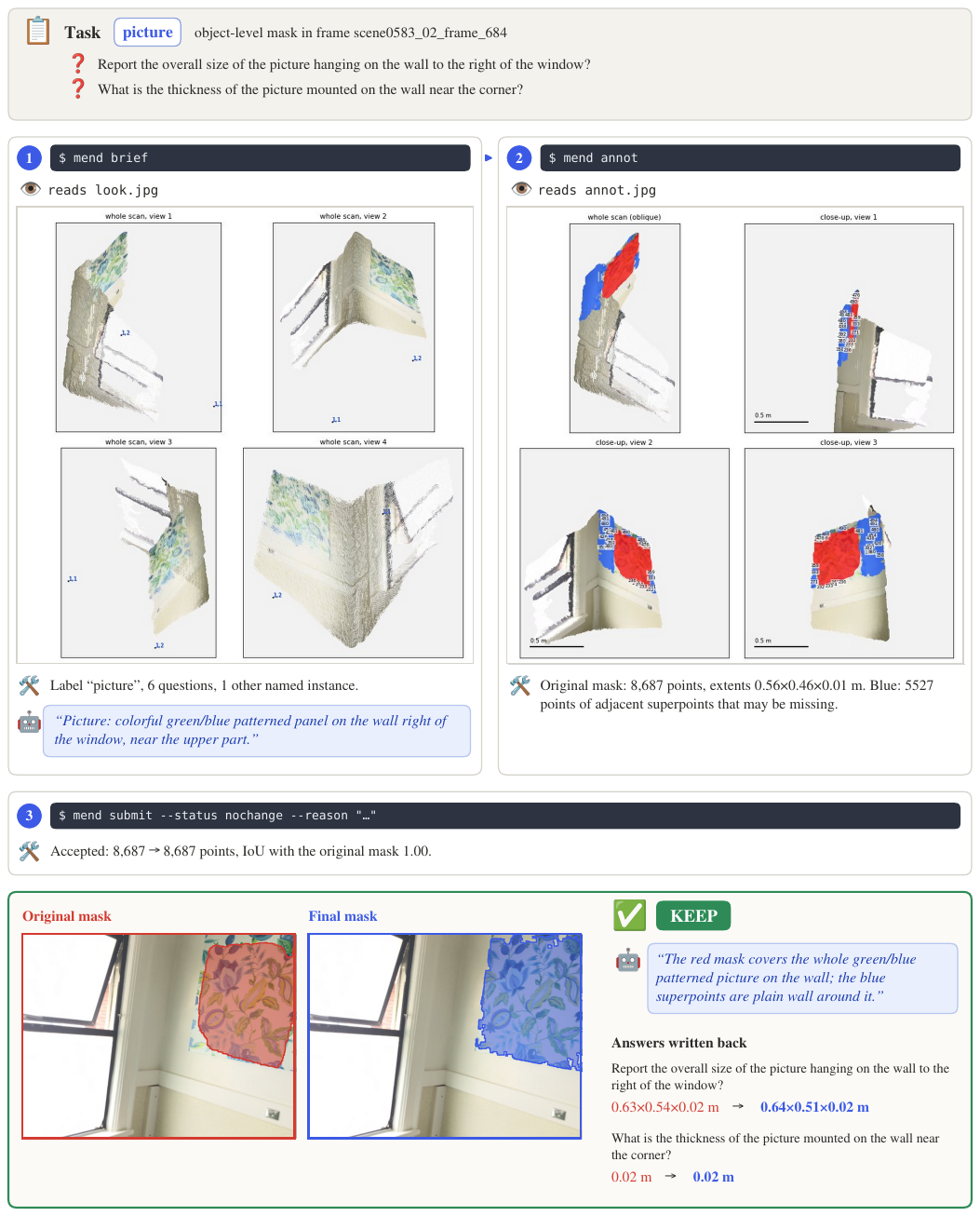}
\caption{\textbf{Complete record of a \textsc{keep} session.} The original mask of a picture is already complete; boundary tightening still refines it, so the written-back sizes change slightly. Each step card shows the command (dark bar), the render the agent reads, the toolkit's reply (tool icon) and the agent's own words (robot icon); the bottom card shows the original mask and the final mask projected into the RGB frame, the submitted decision and reason, and the written-back answers.}
\label{fig:supp_rec_keep}
\end{figure*}

\begin{figure*}[tp]
\centering
\includegraphics[width=\linewidth,height=0.92\textheight,keepaspectratio]{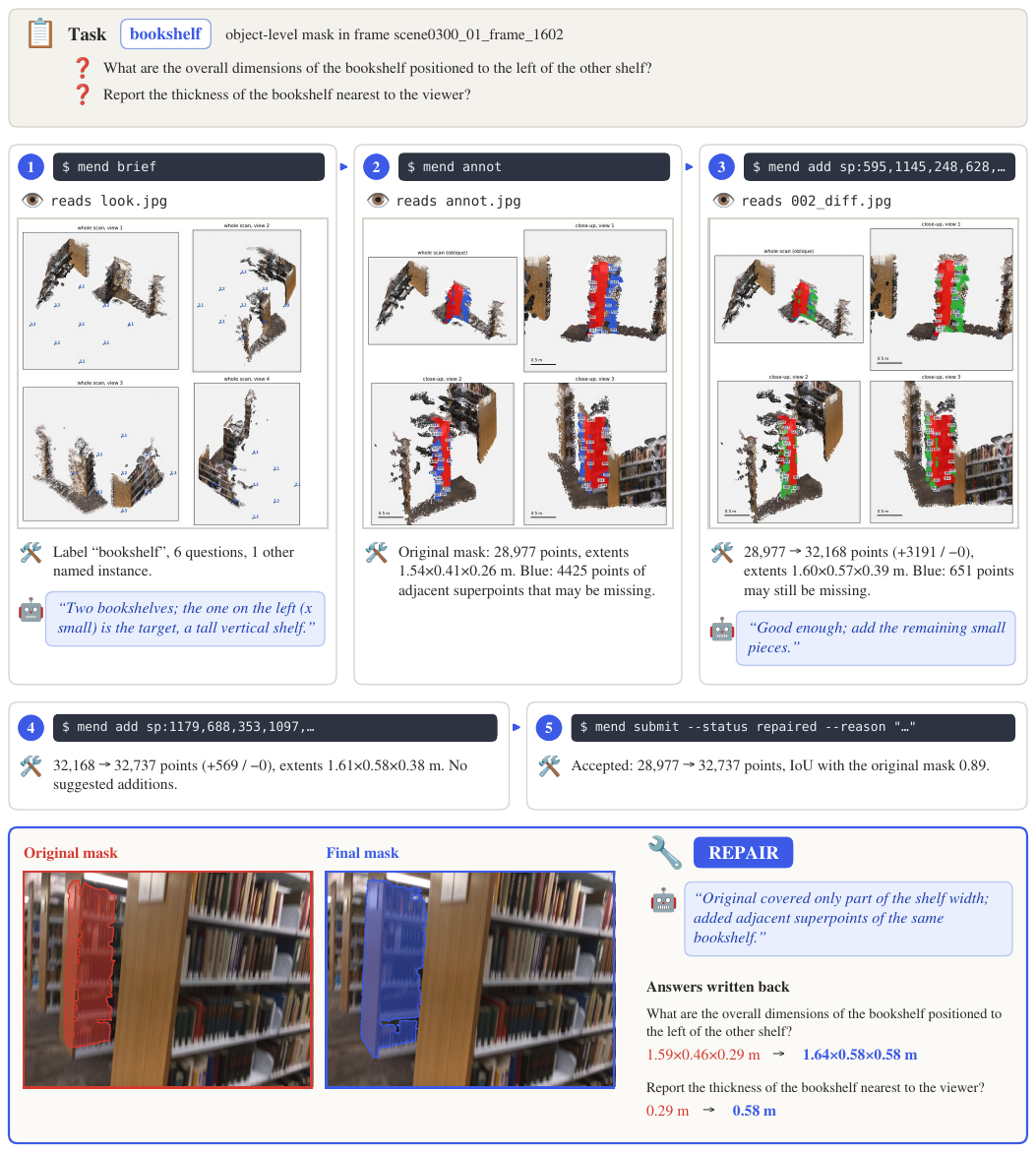}
\caption{\textbf{Complete record of a \textsc{repair} session.} The original mask covers only part of a bookshelf, and the agent adds the missing superpoints in two edits. Each step card shows the command (dark bar), the render the agent reads, the toolkit's reply (tool icon) and the agent's own words (robot icon); the bottom card shows the original mask and the final mask projected into the RGB frame, the submitted decision and reason, and the written-back answers.}
\label{fig:supp_rec_repair}
\end{figure*}

\begin{figure*}[tp]
\centering
\includegraphics[width=\linewidth,height=0.92\textheight,keepaspectratio]{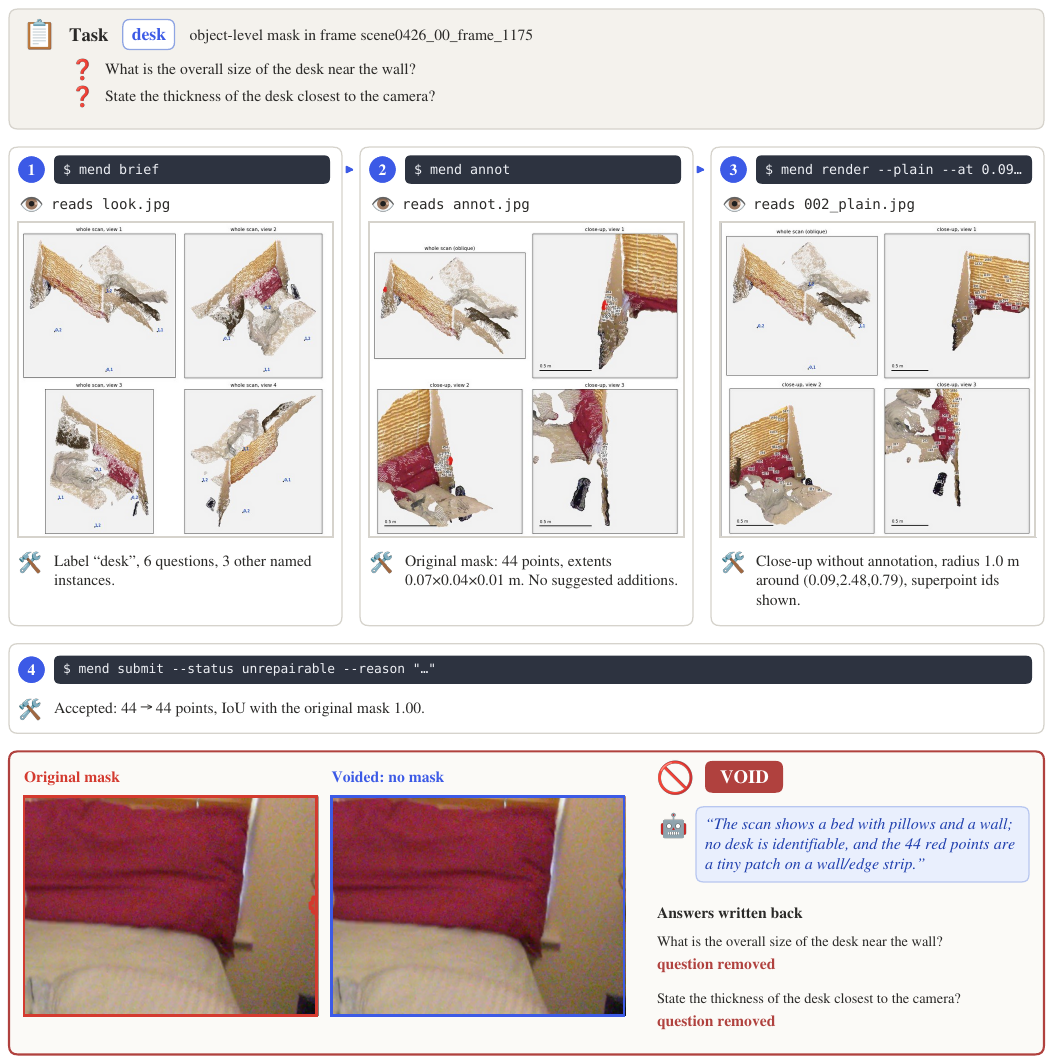}
\caption{\textbf{Complete record of a \textsc{void} session.} The original mask of a desk is a $44$-point patch at the edge of a wall in a bedroom; the frame shows a bed and pillows but no desk, so all its questions are removed. The instance was voided in its first session, and the session shown is its re-check, whose prompt adds the paragraph in the bottom box of \cref{fig:supp_prompt}. Each step card shows the command (dark bar), the render the agent reads, the toolkit's reply (tool icon) and the agent's own words (robot icon); the bottom card shows the original mask and the final mask projected into the RGB frame, the submitted decision and reason, and the written-back answers.}
\label{fig:supp_rec_void}
\end{figure*}

\Cref{fig:supp_rec_keep,fig:supp_rec_repair,fig:supp_rec_void} record one complete session for each decision, from the input to the submitted mask.

\paragraph{Re-check of voided instances.} Voided instances are processed once more in a fresh session with the same rules and an additional instruction: a previous independent check concluded that the object is not visible, this conclusion may be wrong, and \textsc{void} should be kept only after searching the whole frame with close-up renders.

\subsubsection{Boundary tightening}
\label{sec:supp_snap}
Boundary tightening refines the boundary of every \textsc{repair} and \textsc{keep} mask and leaves \textsc{void} instances unchanged; a \textsc{keep} instance whose tightened mask is accepted is counted as repaired.
The mask is projected into the RGB image of the frame with the camera intrinsics and pose: the released RGB-D frames for ScanNet, and the iPhone frames with their aligned poses for ScanNet++, where a depth test restricts the projection to the points visible in the image.
SAM~2 receives the bounding box of the projection together with either the interior pixel farthest from the projection boundary, which yields three candidate masks, or the deepest pixels of three $k$-means clusters of the projection, which yields one more.
Each candidate is lifted to the points that project inside it, points with fewer than $5$ neighbors within $3$\,cm are removed, and the candidate with the highest 3D IoU with the agent's mask is selected; on ScanNet++ the IoU is computed over visible points, and points outside the image keep their agent assignment.
Of the selected mask, only the largest component under $8$\,cm single linkage is kept, which removes background points seen through the image-space boundary.
When the 3D IoU is below $0.5$, SAM~2 is taken to have segmented a different object and the agent's mask is kept.
Tightening is accepted for $2{,}474$ of $2{,}759$ repaired ScanNet validation instances, $1{,}205$ of $1{,}295$ on ScanNet++, $42{,}003$ of $47{,}351$ on the ScanNet training set, and $19{,}622$ of $21{,}156$ on the ScanNet++ training set; ScanNet++ training scenes without iPhone frames ($783$ instances) keep the agent's mask.

\subsubsection{Verdict and write-back}
\label{sec:supp_writeback}
The verdict of the agent, \textsc{keep}, \textsc{repair}, or \textsc{void}, determines what happens to the questions of an instance.
All decisions of a frame are applied together.
A repaired instance takes the points of its new mask; points that it gives up are unassigned, and points it takes from another instance change that instance as well, whose questions are then recomputed too.
When two repairs claim the same point, the point stays with its original owner, or with the instance of smaller identifier if it had none.
Questions are then handled by type: sizes and distances of changed instances are recomputed with \cref{eq:size} and the benchmark's distance definition and written into the original answer template with the same units and decimals; size comparisons are removed if the recomputed volumes reverse the stated order; distances to the camera are removed because the camera pose is not part of the input; questions whose recomputed masks have fewer than $10$ points are removed; grounding and relational questions are kept with the new masks.
\Cref{tab:supp_writeback} gives the counts.
After write-back, a geometric consistency check that recomputes each numeric answer from its masks finds no disagreement on the repaired validation instances and $8$ among $394{,}551$ questions of repaired training instances.

\begin{table}[h]
\centering
\footnotesize
\setlength{\tabcolsep}{4pt}
\begin{tabular}{@{}lrr@{}}
\toprule
Questions (object level) & ScanNet val & ScanNet++ val \\
\midrule
recomputed, value changed & 22,099 & 11,809 \\
recomputed, value unchanged & 1,147 & 572 \\
removed: void instance & 3,148 & 2,303 \\
removed: distance to camera & 2,791 & 1,489 \\
removed: comparison reversed & 68 & 45 \\
removed: fewer than $10$ points & 0 & 67 \\
kept: grounding / relations & 3,928 & 2,165 \\
kept: instance unchanged & 1,469 & 0 \\
\midrule
total & 34,650 & 18,450 \\
\bottomrule
\end{tabular}
\caption{Effect of write-back on all object-level validation questions after boundary tightening. ScanNet keeps the released answers of instances whose mask is unchanged; ScanNet++ recomputes every answer from the masks, since the released masks do not reproduce the released answers. \emph{Value changed} is relative to the released answer.}
\label{tab:supp_writeback}
\end{table}

\subsection{Human verification}
\label{sec:supp_audit}
\begin{figure*}[t]
\centering
\fbox{\parbox{0.97\textwidth}{\small
\textbf{\normalsize Human Verification Protocol}
\begin{itemize}\setlength{\itemsep}{1pt}
\item Each item is one annotated instance in one frame. The interface shows the frame's colored point cloud in 3D (free rotation, zoom, and panning), the instance label, and the questions that refer to it, without answers. Candidate masks are overlaid one at a time and can be switched freely.
\item A mask is correct if it covers \textbf{all points of the labeled object (or part) that are visible in this frame, and nothing else}. Parts that were never scanned do not count; an object cut off by the frame boundary or seen from one side is still identifiable, and its visible part is the correct mask.
\item Mark \textbf{every} candidate that is correct; several candidates can be correct. Candidates that differ by at most $10$ points or have IoU $\ge0.95$ are merged into one before display.
\item If no candidate is correct, choose one of: \textbf{Void}, the object is not visible in this frame or it cannot be determined which object is meant; \textbf{Repairable}, the object is visible and identifiable but no candidate covers it correctly; \textbf{Unsure}, the evidence is insufficient to decide.
\item Candidate A is the original annotation. Each candidate is labeled with its source, and the agent's one-sentence reason is shown.
\end{itemize}
\vspace{-2pt}
\textbf{Scoring (applied afterwards, not shown to the annotator).} A \textsc{repair} or \textsc{keep} decision of \mend is correct if its mask has IoU $\ge0.8$ with, or differs by at most $10$ points from, a candidate marked correct; a \textsc{void} decision is correct only if the instance is marked \textbf{Void}. The original annotation is correct if it is marked correct.
}}
\caption{\textbf{Protocol for the human verification of \mend.}}
\label{fig:supp_audit_protocol}
\end{figure*}

Verification follows the protocol in \cref{fig:supp_audit_protocol}.
Each sampled instance is inspected in a web interface that shows the frame's point cloud with the candidate masks, \ie the original annotation and the \mend result (merged into one candidate when they coincide), each labeled with its source and accompanied by the agent's one-sentence reason.
For each instance the annotator marks the correct candidates, voids the instance, or marks it as repairable with no correct candidate.
A \textsc{repair} or \textsc{keep} decision counts as correct if its mask has IoU $\ge0.8$ with a candidate marked correct; a \textsc{void} decision counts as correct only if the instance is also voided.

Each dataset contributes 100 instances sampled uniformly from all object instances of the validation frames (\cref{tab:supp_audit}).
\mend decides correctly for 90 ScanNet and 91 ScanNet++ instances, and the original annotation is correct for 29 and 57.
A second pass on the same instances applies a stricter criterion, the right object with a tight boundary: the agent's masks meet it for 13 ScanNet and 28 ScanNet++ instances, and the masks after boundary tightening for 84 on both datasets.
Compared pairwise, tightening improves the boundary of 76 ScanNet and 74 ScanNet++ instances, leaves 24 and 25 unchanged, and worsens one ScanNet++ instance.
Part-level masks were verified on 148 validation instances drawn mostly from those flagged by consistency rules, where an earlier version of \mend without boundary tightening is correct for $86\%$ of the parts.

\begin{table}[h]
\centering
\footnotesize
\addtocounter{table}{-1}\renewcommand{\thetable}{S\arabic{table}b}\renewcommand{\theHtable}{S\arabic{table}b}  %
\setlength{\tabcolsep}{2.5pt}
\begin{tabular}{@{}lcccc@{}}
\toprule
& \multicolumn{2}{c}{ScanNet} & \multicolumn{2}{c}{ScanNet++} \\
\cmidrule(lr){2-3}\cmidrule(lr){4-5}
& correct & tight bound. & correct & tight bound. \\
\midrule
Original annotation & 29 & -- & 57 & -- \\
\mend agent & 90 & 13 & 91 & 28 \\
+ tightening & -- & 84 & -- & 84 \\
\bottomrule
\end{tabular}
\caption{\textbf{Human verification on 100 random object instances per dataset} (\% correct). The original annotation counts as correct only if it is marked correct itself, a \mend mask if it has IoU $\ge0.8$ with a candidate marked correct. The tight-boundary criterion is applied to the two stages of \mend; boundary tightening keeps the agent's keep, repair, and void decisions.}
\label{tab:supp_audit}
\end{table}

\subsection{Dataset composition}
\label{sec:supp_bench}
\bench keeps the frames, questions, and answer templates of Ground3D-LMM~\cite{ground3dlmm} and replaces the masks and the numeric answers that depend on them.
Each frame is a back-projected RGB-D view of one scene with object- and part-level instance masks, and every question refers to one or two of these instances through \texttt{<SEG>} tokens.
ScanNet covers $1{,}433$ training scenes, which include $232$ scenes of the official ScanNet validation set, and $80$ validation scenes; ScanNet++ covers the $843$ scenes of the official training set and $48$ validation scenes.
\Cref{fig:supp_bench} shows the share of each task and \cref{tab:supp_bench} the question counts after write-back.

\paragraph{Numeric tasks.} Their answers are computed from the masks and are recomputed after repair (\cref{sec:repair}).
\emph{Size estimation} asks for the overall dimensions or the length of a referred object or part (``What are the overall dimensions of the couch?''), answered with the extents of \cref{eq:size} in meters.
\emph{Grounded dimension reasoning} asks the model to segment the target and report its dimensions (``Segment the couch and report its overall size in length, width, and thickness.'').
\emph{Distance estimation} asks for the distance between two instances, defined on their masks as in \cref{sec:bench}.
\emph{Size comparison} asks which of two instances is larger and states both sizes in the answer; a comparison whose ordering flips after repair is removed.

\paragraph{Qualitative tasks.} Their answers do not contain numbers and are kept; only the masks they refer to are repaired.
\emph{Functional grounding} refers to an object or part by its use (``Which part of the sofa can a person use to rest their arm?''), \emph{relative position} asks whether one instance is left or right of another from the viewer, \emph{relative depth} asks which instance is closer to the camera, and \emph{existence verification} asks whether a named object is present (``Can you see a coffee table in the scene?''), with absent objects as negatives. Multi-turn dialogues combine these questions within one frame.

\begin{table}[h]
\centering
\footnotesize
\setlength{\tabcolsep}{2pt}
\begin{tabular}{@{}llrrrr@{}}
\toprule
& & \multicolumn{2}{c}{train} & \multicolumn{2}{c}{validation} \\
\cmidrule(lr){3-4}\cmidrule(lr){5-6}
& Task & ScanNet & ScanNet++ & ScanNet & ScanNet++ \\
\midrule
& frames & 21,312 & 7,735 & 1,190 & 448 \\
& scenes & 1,433 & 843 & 80 & 48 \\
\midrule
\multirow{7}{*}{Object} & size estimation$^\ast$ & 201,196 & 96,737 & 11,708 & 5,872 \\
& grounded dimension$^\ast$ & 203,597 & 96,938 & 11,858 & 5,880 \\
& distance estimation$^\ast$ & 11,452 & 4,815 & 688 & 299 \\
& size comparison$^\ast$ & 4,683 & 4,733 & 311 & 330 \\
& functional grounding & 49,317 & 23,366 & 2,846 & 1,428 \\
& relative position & 8,687 & 4,748 & 507 & 299 \\
& relative depth & 12,111 & 6,936 & 725 & 438 \\
\midrule
\multirow{8}{*}{Part} & size estimation$^\ast$ & 182,914 & 84,180 & 9,556 & 2,984 \\
& grounded dimension$^\ast$ & 187,235 & 104,126 & 9,795 & 3,652 \\
& distance estimation$^\ast$ & 40,548 & 21,911 & 2,072 & 540 \\
& size comparison$^\ast$ & 34,057 & 16,531 & 1,746 & 479 \\
& functional grounding & 45,770 & 27,243 & 2,388 & 944 \\
& relative position & 47,386 & 22,607 & 2,514 & 548 \\
& relative depth & 40,967 & 22,909 & 2,093 & 563 \\
& existence verification & 31,824 & 12,509 & 1,720 & 622 \\
\midrule
& multi-turn dialogues & 21,000 & 3,290 & -- & -- \\
\bottomrule
\end{tabular}
\caption{\textbf{Composition of \bench} (number of questions). $^\ast$Numeric tasks, whose answers are recomputed from the repaired masks.}
\label{tab:supp_bench}
\end{table}

\paragraph{Release and license.}
\bench is released as annotations on top of the Ground3D-LMM data: for every frame, the object- and part-level masks as point indices, the questions with recomputed answers, and the decision of \mend for every instance.
The point clouds are obtained from ScanNet~\cite{scannet} and ScanNet++~\cite{scannetpp} under their terms of use, which permit non-commercial research and educational use, and the annotations attach to them by frame name.
The annotations are licensed under CC BY-NC 4.0, the license of the Ground3D-LMM data.
The code of \method and \mend is released under Apache 2.0, and the \method weights, trained on these data, are released for non-commercial research use.
All three will be released.

\section{Implementation Details}
\label{sec:supp_hparams}
\paragraph{Settings.} \Cref{tab:supp_hparams} lists the settings used for all models trained in this paper; the compared models are described after it.

\begin{table}[h]
\centering
\footnotesize
\setlength{\tabcolsep}{3pt}
\begin{tabular}{@{}lr@{}}
\toprule
Setting & Value \\
\midrule
\multicolumn{2}{@{}l}{\emph{Training}} \\
 initialization & Ground3D-LMM 3D-only \\
backbone & Qwen3-VL-4B, LoRA $r{=}32$, $\alpha{=}64$ \\
optimizer & AdamW, lr $10^{-5}$, weight decay $0.05$ \\
epochs / iterations & $5+1$ / $43{,}572$ \\
batch & $1$ frame per GPU $\times$ $4$ GPUs \\
questions per frame & $10$, sampled uniformly \\
\midrule
\multicolumn{2}{@{}l}{\emph{\readout}} \\
 attention tokens $K$ & $16$ (query dim.\ $128$) \\
extent directions $D$ / tokens $K_e$ & $256$ / $16$ \\
temperature $\tau$ & $0.01$\,m \\
mask penalty $\gamma$ & $0.5$\,m per nat \\
reference radius $r_0$ & $0.35$\,m \\
empty-region threshold & $\sum_i\sigma(z_i)<0.5$ \\
\midrule
\multicolumn{2}{@{}l}{\emph{Scale training}} \\
 unscaled probability $p_0$ & $1/3$ \\
$\mu_t$, $\sigma_t$ & $3$, $1$ \\
$t_{\max}$ & $5$ \\
ramp fraction $\eta$ & $0.5$ \\
minimum measurement & $0.01$\,m \\
\midrule
\multicolumn{2}{@{}l}{\emph{Evaluation}} \\
 accuracy ratio threshold & $1.25$ \\
scales $\alpha$ & $\{0.5, 1, 2\}$ \\
\bottomrule
\end{tabular}
\caption{Implementation details.}
\label{tab:supp_hparams}
\end{table}

\paragraph{Compared models and their inputs.}
\label{sec:supp_models}
Ground3D-LMM~\cite{ground3dlmm} (released 3D-only weights) is the baseline and the initialization of all our models; Ground3D-LMM and \method receive the frame point cloud, multiplied by $\alpha$ under rescaling.
3D-LLaVA~\cite{3dllava} also takes a point cloud and outputs a point-level mask; it receives the same frames and questions as Ground3D-LMM.
LEO, Chat-Scene, LL3DA, and LLaVA-3D answer from full scenes.
All compared models receive metric 3D input, as point clouds or posed RGB-D, since the study concerns whether such input is read; video models trained on spatial QA~\cite{spatialmllm} take RGB frames without metric geometry that the intervention could rescale.
All external models use released weights.

\paragraph{Grounding and rescaling of the full-scene models.} In the scale intervention the category is unique in the scene, so its name identifies the target for every model. LEO receives the ground-truth instance segmentation with the target among its object tokens; metric information enters through the box center and size of each object (in meters), which $\alpha$ multiplies. Chat-Scene receives its Mask3D~\cite{mask3d} proposals, and the target is referred to by the identifier of the proposal whose axis-aligned box has the highest 3D IoU with the ground-truth box (median IoU $0.86$; $\geq0.5$ for $80.6\%$ and $\geq0.25$ for $92.7\%$ of the objects). Its object features are computed from unit-normalized points and its location embedding is disabled, so its input contains no metric quantity and does not change with $\alpha$. LL3DA receives the scene mesh vertices multiplied by $\alpha$, and LLaVA-3D the posed RGB-D frames with depth and camera translations multiplied by $\alpha$, so that the back-projected coordinates scale by $\alpha$.

\begin{table*}[t]
\centering
\footnotesize
\setlength{\tabcolsep}{3pt}
\begin{tabular}{@{}lcccccccccccccc@{}}
\toprule
& & & \multicolumn{3}{c}{ScanNet ($547$ obj.) Acc@1.25$\uparrow$} & \multicolumn{2}{c}{slope $\bar s_\alpha\uparrow$} & \multicolumn{6}{c}{VSI-Bench / ReVSI Acc@1.25$\uparrow$} \\
\cmidrule(lr){4-6}\cmidrule(lr){7-8}\cmidrule(lr){9-14}
Model & Readout & Scale & $\alpha{=}0.5$ & $\alpha{=}1$ & $\alpha{=}2$ & $0.5$ & $2$ & VSI & ReVSI & VSI$^{\text{new}}$ & ReVSI$^{\text{new}}$ & VSI$^{\text{seen}}$ & ReVSI$^{\text{seen}}$ \\
\midrule
Ground3D-LMM & $\times$ & $\times$ & 29.98 & 25.90 & 2.50 & 0.02 & 0.00 & 21.7 & 27.1 & 15.0 & 10.5 & 21.2 & 31.5 \\
\readout only & \checkmark & $\times$ & 17.40 & \underline{42.29} & 6.52 & 0.08 & 0.04 & \underline{25.0} & 38.1 & 27.5 & 10.5 & 25.8 & \underline{47.8} \\
Scale training only & $\times$ & uniform & 29.98 & 17.58 & 6.46 & 0.24 & 0.42 & 5.0 & 16.1 & 7.5 & 10.5 & 7.3 & 13.0 \\
Non-uniform scaling & \checkmark & per axis & 27.48 & 39.61 & \textbf{35.37} & 0.66 & 0.65 & 16.7 & 28.8 & \textbf{37.5} & \textbf{21.1} & 27.8 & 30.4 \\
Uniform scaling & \checkmark & uniform & \textbf{40.98} & \underline{42.29} & 27.03 & \underline{0.79} & \textbf{0.79} & \textbf{30.0} & \underline{39.8} & 27.5 & \underline{15.8} & \underline{28.5} & \textbf{52.2} \\
\midrule
\method (ours) & \checkmark & uniform & \underline{40.13} & \textbf{45.25} & \underline{30.47} & \textbf{0.80} & \underline{0.77} & \textbf{30.0} & \textbf{42.4} & \underline{32.5} & \underline{15.8} & \textbf{29.1} & \textbf{52.2} \\
\bottomrule
\end{tabular}
\caption{\textbf{Ablations at every scale and on VSI-Bench / ReVSI.} VSI / ReVSI: $60$ / $118$ questions, each answered on a released frame that shows at least $90\%$ of the target's longest extent (size) or $50\%$ of each object (distance); new: $40$ / $19$ questions whose targets appear in no released frame, answered on frames back-projected from the raw RGB-D stream; seen: $151$ / $92$ questions in official ScanNet validation scenes that are in the Ground3D-LMM training set.}
\label{tab:supp_ablation}\label{sec:supp_convert}
\end{table*}

\paragraph{Non-uniform scaling.}
\label{sec:supp_aniso}
The non-uniform-scaling ablation of \cref{tab:supp_ablation} replaces the single factor $\lambda$ of \cref{eq:scaleaug} with three factors $(\lambda_x,\lambda_y,\lambda_z)$, drawn independently from the same distribution, and multiplies each point coordinate by the factor of its axis; as in uniform scaling, the encoder's voxel grid is unchanged.
A stretched object mixes the three factors in its principal extents, so the answers are not multiplied by a single factor. Each numeric answer is instead measured on its referred masks with \cref{eq:size} or the distance definition before and after scaling, and multiplied by the ratio of the two measurements; on ScanNet++ this keeps the released answer at $\lambda=1$.
Questions are removed from the sample when their text contains a measurement, when they ask for the distance to the camera, when the measurement cannot be computed from the masks, or when a size comparison reverses its order; multi-turn dialogues that contain measurements are removed as well. Qualitative questions are kept, since a positive scaling of each axis preserves left--right, front--back, and above--below relations. A frame with no remaining question is used unscaled.

\section{Additional Results}
\label{sec:supp_results}
The results below follow the order of \cref{sec:exp}, after the question templates: qualitative examples of the scale intervention, ablations at every scale with the external subsets, results per task, and the accuracy threshold.

\subsection{Question templates}
\label{sec:supp_probe}
In the scale intervention each object is asked ``What is the overall size of the \{label\}?'' and ``Provide the length of the \{label\}?'', the Ground3D-LMM templates. The four general 3D-LLMs receive the suffix ``Answer with three numbers in meters: length, width and height.'' or ``Answer with a single number in meters.'', and their answer is started with ``The \{label\} measures'' or ``The length of the \{label\} is'', which the model continues. Without this prefix the four models give no number for $47$--$70\%$ of the questions; with it, LEO, Chat-Scene, and LLaVA-3D answer $95$--$100\%$ of the questions with a number and LL3DA $54\%$ (\cref{tab:probe}).
On VSI-Bench and ReVSI every model receives ``Provide the length of the \{object\}?'' and ``How far apart are the \{A\} and the \{B\}?''; the four full-scene models receive the suffix ``Answer with a single number in meters.'' and an answer started with ``The length of the \{object\} is'' or ``The distance between the \{A\} and the \{B\} is''. The original VSI-Bench size questions ask for centimeters, which contradicts this suffix; with the original wording LEO and LL3DA give a number for only $52\%$ and $28\%$ of the questions.
Numbers are parsed with their units (millimeters, centimeters, meters, inches, feet) and converted to meters; a number without a unit takes the next explicit unit, and meters otherwise. For answers with several numbers the largest is used.

\subsection{Rescaling examples}
\label{sec:supp_examples}
\begin{figure*}[tp]
\centering
\includegraphics[width=.245\linewidth]{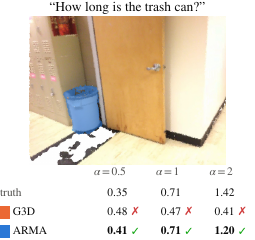}\hfill\includegraphics[width=.245\linewidth]{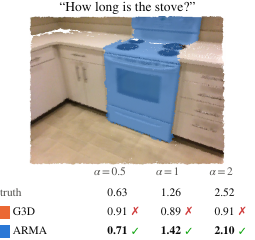}\hfill\includegraphics[width=.245\linewidth]{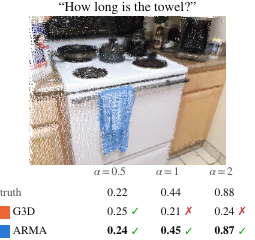}\hfill\includegraphics[width=.245\linewidth]{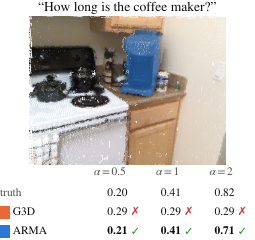}\\[2pt]
\includegraphics[width=.245\linewidth]{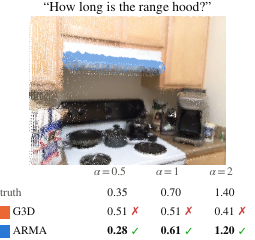}\hfill\includegraphics[width=.245\linewidth]{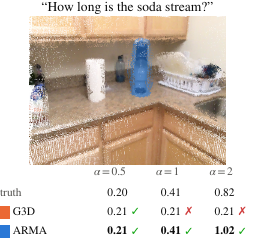}\hfill\includegraphics[width=.245\linewidth]{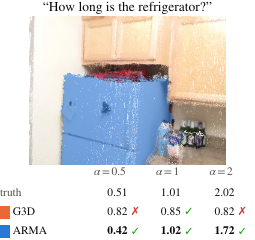}\hfill\includegraphics[width=.245\linewidth]{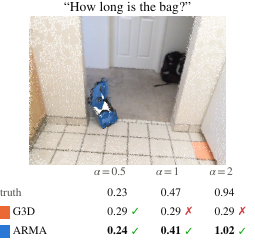}\\[2pt]
\includegraphics[width=.245\linewidth]{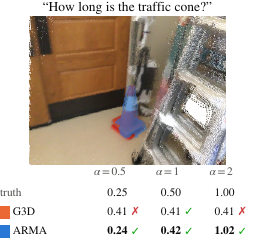}\hfill\includegraphics[width=.245\linewidth]{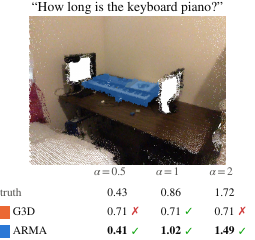}\hfill\includegraphics[width=.245\linewidth]{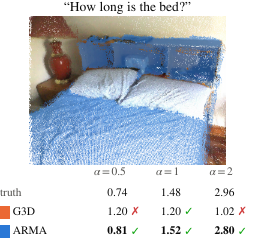}\hfill\includegraphics[width=.245\linewidth]{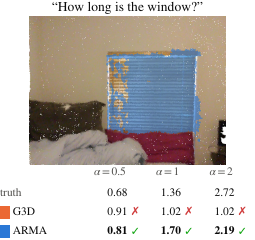}\\[2pt]
\includegraphics[width=.245\linewidth]{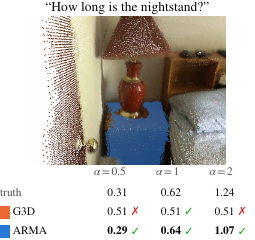}\hfill\includegraphics[width=.245\linewidth]{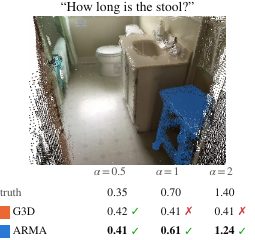}\hfill\includegraphics[width=.245\linewidth]{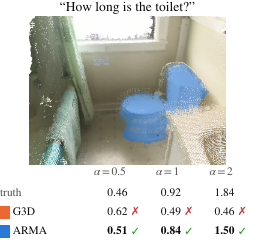}\hfill\includegraphics[width=.245\linewidth]{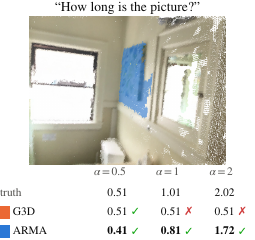}\\[2pt]
\includegraphics[width=.245\linewidth]{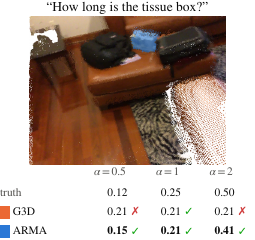}\hfill\includegraphics[width=.245\linewidth]{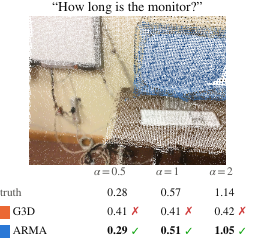}\hfill\includegraphics[width=.245\linewidth]{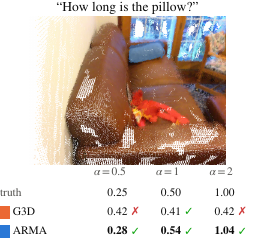}\hfill\includegraphics[width=.245\linewidth]{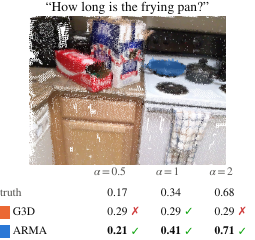}\\[2pt]
\caption{\textbf{Twenty objects under rescaling.} Each panel shows the frame point cloud once (rescaling changes only its size), rendered from the camera that captured it, with the queried object in blue; the table lists the true length and the answers of Ground3D-LMM and \method at $\alpha=0.5,1,2$ (\cmark: within $1.25\times$ of the truth).}
\label{fig:supp_examples}
\end{figure*}

\Cref{fig:supp_examples} shows twenty objects of the scale intervention on which \method is within $1.25\times$ of the truth at all three scales and Ground3D-LMM is not, one per category.

\subsection{Ablations at every scale and on external benchmarks}
\label{sec:supp_ablation}

\Cref{tab:supp_ablation} extends the ablation of \cref{tab:ablation}.
\readout without scale training matches uniform scaling at the original scale ($42.29$) and is third on ReVSI, but falls to $17.40$ and $6.52$ once the scene is rescaled: it reads the region and still answers with typical sizes.
Scale training without the readout is the least accurate model on every external subset, tied with two others on ReVSI new frames.
Non-uniform scaling rescales each axis independently (\cref{sec:supp_aniso}), which changes object shape as well as size. It is the most accurate model at $\alpha=2$ and on the two new-frame subsets, and it trails uniform scaling at $\alpha=0.5$ and $\alpha=1$ and on four of the six external subsets, with a lower slope ($0.66$ / $0.65$). On the repaired validation sets at $\alpha=1$ it reaches $32.48$ on ScanNet and $28.79$ on ScanNet++, below uniform scaling ($35.22$ and $29.94$). Uniform scaling keeps the shapes the model meets at test time and gives the most consistent model across scales and benchmarks.

\subsection{Results per task}
\label{sec:supp_pertask}

\begin{figure*}[tp]
\centering
\includegraphics[width=.86\linewidth]{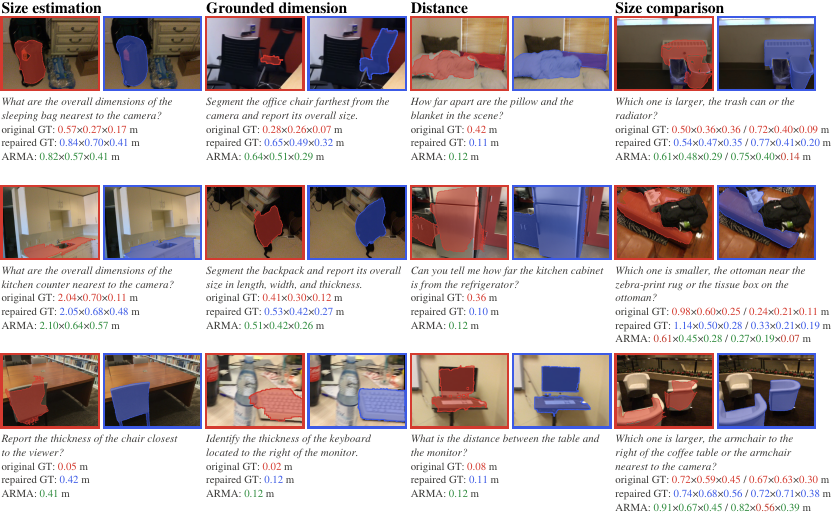}\par\smallskip
\includegraphics[width=.86\linewidth]{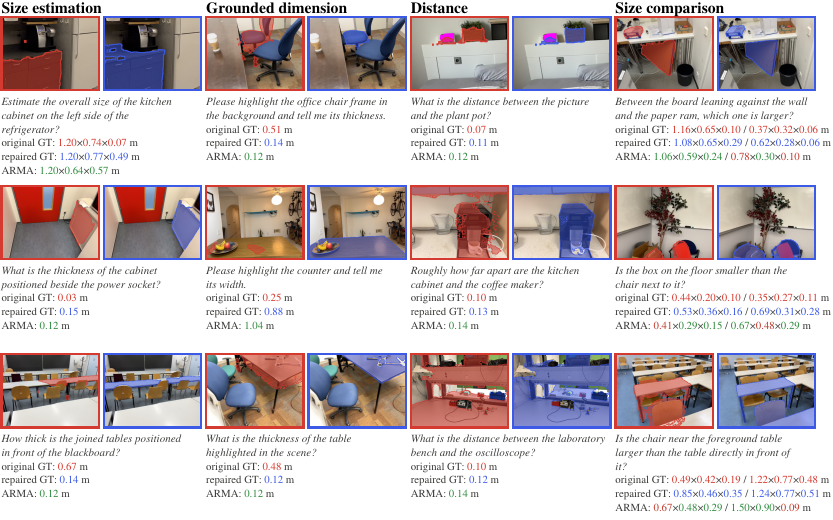}
\caption{\textbf{Three examples per numeric task} on ScanNet (top) and ScanNet++ (bottom) validation frames, original masks (red) and repaired masks (blue) projected into the RGB frame (the iPhone frame on ScanNet++). Model answers are colored per value: green within $1.25\times$ of the repaired ground truth, red otherwise. On ScanNet++ both ground truths are recomputed from the masks as in \cref{tab:main}.}
\label{fig:supp_qual}
\end{figure*}
\begin{table*}[tp]
\centering
\begin{minipage}[t]{0.5\linewidth}
\centering
\footnotesize
\setlength{\tabcolsep}{2pt}
\begin{tabular}{@{}lrccccc@{}}
\toprule
Task & $n$ & \begin{tabular}[b]{@{}c@{}}Text\\[-1pt]only\end{tabular} & \begin{tabular}[b]{@{}c@{}}3D-\\[-1pt]LLaVA\end{tabular} & G3D & \begin{tabular}[b]{@{}c@{}}\method\\[-1pt](ours)\end{tabular} & $\Delta$ \\
\midrule
\multicolumn{7}{@{}l}{\emph{ScanNet}} \\
size est. & 11{,}708 & 24.02 & 0.81 & 31.68 & \textbf{36.81} & $+5.13$ \\
grounded dim. & 11{,}858 & 27.64 & 1.00 & 30.84 & \textbf{37.58} & $+6.73$ \\
distance & 688 & 11.77 & 6.25 & \textbf{15.55} & 12.06 & $-3.49$ \\
size comp. & 311 & 16.20 & 0.00 & 33.92 & \textbf{35.64} & $+1.71$ \\
\midrule
\multicolumn{7}{@{}l}{\emph{ScanNet++}} \\
size est. & 5{,}871 & 25.16 & 2.40 & 31.74 & \textbf{32.01} & $+0.27$ \\
grounded dim. & 5{,}879 & 25.61 & 1.15 & \textbf{32.31} & 32.00 & $-0.31$ \\
distance & 299 & \textbf{13.71} & 10.03 & 12.04 & 10.70 & $-1.34$ \\
size comp. & 330 & 13.49 & 0.00 & \textbf{30.76} & 29.44 & $-1.31$ \\
\bottomrule
\end{tabular}
\caption{\textbf{Acc@1.25 per task on the repaired ground truth} (ScanNet++ answers recomputed as in \cref{tab:main}). Text only and 3D-LLaVA: all their questions, as in \cref{tab:main}. $\Delta$: \method minus Ground3D-LMM on the same questions.}
\label{tab:supp_pertask}
\end{minipage}\hfill
\begin{minipage}[t]{0.47\linewidth}
\centering
\footnotesize
\setlength{\tabcolsep}{3pt}
\begin{tabular}{@{}lccccc@{}}
\toprule
& mean & \begin{tabular}[b]{@{}c@{}}size\\[-1pt]estimation\end{tabular} & \begin{tabular}[b]{@{}c@{}}grounded\\[-1pt]dimension\end{tabular} & distance & \begin{tabular}[b]{@{}c@{}}size\\[-1pt]comparison\end{tabular} \\
\midrule
\multicolumn{6}{@{}l}{\emph{ScanNet}} \\
Ground3D-LMM & \textbf{37.72} & \textbf{39.16} & \textbf{39.09} & \textbf{37.72} & \textbf{34.92} \\
\method (ours) & 35.73 & 36.91 & 37.11 & 36.14 & 32.74 \\
\midrule
\multicolumn{6}{@{}l}{\emph{ScanNet++}} \\
Ground3D-LMM & \textbf{25.65} & \textbf{25.85} & \textbf{25.97} & 24.57 & \textbf{26.22} \\
\method (ours) & 25.57 & 25.69 & 25.94 & \textbf{24.70} & 25.97 \\
\bottomrule
\end{tabular}
\caption{\textbf{Segmentation mIoU per task} against the original masks, on all object-level numeric questions of the validation sets (mean: average over the four tasks, as in Ground3D-LMM~\cite{ground3dlmm}).}
\label{tab:supp_pertask_miou}
\end{minipage}
\par\bigskip
\footnotesize
\setlength{\tabcolsep}{4pt}
\begin{tabular}{@{}lccccccccc@{}}
\toprule
& \multicolumn{4}{c}{\cref{tab:main}} & \multicolumn{5}{c}{scale intervention (\cref{tab:probe,tab:scale})} \\
\cmidrule(lr){2-5}\cmidrule(lr){6-10}
& \multicolumn{2}{c}{ScanNet} & \multicolumn{2}{c}{ScanNet++} & \multicolumn{3}{c}{ScanNet} & \multicolumn{2}{c}{ScanNet++} \\
\cmidrule(lr){2-3}\cmidrule(lr){4-5}\cmidrule(lr){6-8}\cmidrule(lr){9-10}
Model & original GT & repaired GT & original GT & repaired GT & $\alpha{=}0.5$ & $\alpha{=}1$ & $\alpha{=}2$ & $\alpha{=}0.5$ & $\alpha{=}2$ \\
\midrule
\multicolumn{10}{@{}l}{\emph{$\tau=1.25$}} \\
Text only & 24.37 & 25.41 & 24.23 & 24.96 & 10.73 & 29.22 & 16.42 & 8.20 & 18.86 \\
3D-LLaVA & 0.96 & 1.04 & 1.91 & 1.92 & 0.64 & 1.65 & 0.91 & 0.91 & 2.44 \\
LEO & -- & -- & -- & -- & 0.55 & 9.05 & 23.67 & -- & -- \\
Chat-Scene & -- & -- & -- & -- & 6.03 & 11.15 & 16.27 & -- & -- \\
LL3DA & -- & -- & -- & -- & 0.64 & 6.49 & 16.91 & -- & -- \\
LLaVA-3D & -- & -- & -- & -- & 12.43 & 28.98 & 14.35 & -- & -- \\
Ground3D-LMM & 35.54 & 30.85 & \textbf{31.08} & \textbf{31.51} & 29.98 & 25.90 & 2.50 & 13.00 & 13.64 \\
\method (ours) & \textbf{35.81} & \textbf{36.47} & 30.27 & 31.42 & \textbf{40.13} & \textbf{45.25} & \textbf{30.47} & \textbf{28.49} & \textbf{30.20} \\
\midrule
\multicolumn{10}{@{}l}{\emph{$\tau=1.5$}} \\
Text only & 39.46 & 41.43 & 40.22 & 41.78 & 22.55 & 49.54 & 29.07 & 15.53 & 33.07 \\
3D-LLaVA & 1.76 & 1.75 & 3.20 & 3.55 & 1.92 & 3.93 & 1.92 & 1.83 & 4.31 \\
LEO & -- & -- & -- & -- & 1.83 & 19.93 & 40.68 & -- & -- \\
Chat-Scene & -- & -- & -- & -- & 11.61 & 21.57 & 29.98 & -- & -- \\
LL3DA & -- & -- & -- & -- & 1.01 & 11.33 & 27.15 & -- & -- \\
LLaVA-3D & -- & -- & -- & -- & 24.95 & 47.62 & 26.23 & -- & -- \\
Ground3D-LMM & \textbf{56.69} & 52.00 & \textbf{50.93} & 52.19 & 54.33 & 47.90 & 6.52 & 24.00 & 26.39 \\
\method (ours) & 56.20 & \textbf{58.22} & 50.70 & \textbf{52.97} & \textbf{63.59} & \textbf{68.16} & \textbf{54.30} & \textbf{47.13} & \textbf{51.42} \\
\midrule
\multicolumn{10}{@{}l}{\emph{$\tau=2$}} \\
Text only & 58.54 & 61.10 & 59.24 & 61.30 & 42.54 & 70.35 & 50.15 & 29.88 & 55.04 \\
3D-LLaVA & 2.89 & 2.58 & 5.12 & 5.50 & 3.38 & 5.12 & 2.93 & 3.50 & 6.93 \\
LEO & -- & -- & -- & -- & 7.22 & 39.21 & 59.60 & -- & -- \\
Chat-Scene & -- & -- & -- & -- & 19.47 & 38.48 & 45.52 & -- & -- \\
LL3DA & -- & -- & -- & -- & 2.65 & 17.82 & 38.03 & -- & -- \\
LLaVA-3D & -- & -- & -- & -- & 46.25 & 65.45 & 47.71 & -- & -- \\
Ground3D-LMM & \textbf{75.96} & 74.32 & 72.10 & 73.44 & 81.47 & 76.20 & 17.82 & 45.58 & 49.16 \\
\method (ours) & 74.98 & \textbf{78.29} & \textbf{72.48} & \textbf{74.42} & \textbf{84.13} & \textbf{86.50} & \textbf{79.16} & \textbf{69.76} & \textbf{74.10} \\
\bottomrule
\end{tabular}
\caption{\textbf{Acc@$\tau$ for three thresholds $\tau$} on the ratio between answer and ground truth. Left: object-level numeric QA of \cref{tab:main}. Right: the scale intervention, ground truth scaled with the scene; on ScanNet the $547$ objects of \cref{tab:probe}, where the four general 3D-LLMs are scored on the largest number of their answer, Text only and 3D-LLaVA as in \cref{tab:main}, and a missing number counts as wrong; on ScanNet++ the rescaled questions of \cref{tab:scale}. --: not evaluated. The block $\tau=1.25$ reproduces \cref{tab:main,tab:scale}.}
\label{tab:supp_tau}
\end{table*}

\Cref{fig:supp_qual} shows three questions of each task on ScanNet and ScanNet++. Size estimation and grounded dimension reasoning make up $96\%$ of the questions and determine the totals of \cref{tab:main} (\cref{tab:supp_pertask}). On ScanNet, \method leads Ground3D-LMM by $5.1$ and $6.7$ points on these two tasks and by $1.7$ on size comparison, and trails it by $3.5$ points on distance questions. On ScanNet++, \method is on par with Ground3D-LMM on every task.
The masks follow the same pattern against the original annotation (\cref{tab:supp_pertask_miou}): \method is $1.6$ to $2.3$ mIoU below Ground3D-LMM on every ScanNet task and within $0.3$ on ScanNet++, consistent with the single-frame comparison of \cref{tab:seg}, where the gap on ScanNet reverses against the repaired masks.

\subsection{Accuracy threshold}
\label{sec:supp_tau}

All results use $\tau=1.25$; \cref{tab:supp_tau} repeats \cref{tab:main,tab:scale} at $\tau=1.5$ and $2$ and adds the four general 3D-LLMs of \cref{tab:probe} on rescaled scenes.
A looser threshold raises every model, and the comparisons of the main text hold at each threshold.
With the repaired ground truth \method is the most accurate model on ScanNet at every threshold ($36.47$, $58.22$, $78.29$), while with the original ground truth and on ScanNet++ it stays within $1$ point of Ground3D-LMM.
On rescaled scenes \method is the most accurate model at every threshold and scale.
At $\tau=2$ the accepted range spans a factor of four, so fixed answers become correct once the scene is rescaled toward them: Ground3D-LMM reaches $81.47$ on ScanNet at $\alpha=0.5$, and LEO, Chat-Scene, and LL3DA score higher at $\alpha=2$ than at $\alpha=1$, because their median answer is about twice the true length. Text only, which does not see the scene, is above Ground3D-LMM at $\alpha=1$ for $\tau=1.25$ and $1.5$ and drops at both other scales, to $10.73$ and $16.42$ at $\tau=1.25$.
A threshold of $1.25$ keeps the accepted range narrow enough that only an answer that follows the scene stays correct at both scales.

\end{document}